\documentclass[11pt]{article}

\usepackage{comment,url,algorithm,algorithmic,graphicx,subcaption,relsize}
\usepackage{amssymb,amsfonts,amsmath,amsthm,amscd,dsfont,mathrsfs,mathtools,nicefrac}
\usepackage{float,psfrag,epsfig,color,xcolor,url,hyperref}
\usepackage{epstopdf,bbm,mathtools,enumitem}
\usepackage[toc,page]{appendix}
\usepackage[mathscr]{euscript}
\usepackage{wrapfig}
\usepackage{subcaption}
\usepackage[top=1in, bottom=1in, left=1in, right=1in]{geometry}

\def\balign#1\ealign{\begin{align}#1\end{align}}
\def\baligns#1\ealigns{\begin{align*}#1\end{align*}}
\def\balignat#1\ealign{\begin{alignat}#1\end{alignat}}
\def\balignats#1\ealigns{\begin{alignat*}#1\end{alignat*}}
\def\bitemize#1\eitemize{\begin{itemize}#1\end{itemize}}
\def\benumerate#1\eenumerate{\begin{enumerate}#1\end{enumerate}}

\newenvironment{talign*}
 {\csname align*\endcsname}
 {\endalign}
\newenvironment{talign}
 {\csname align\endcsname}
 {\endalign}

\def\balignst#1\ealignst{\begin{talign*}#1\end{talign*}}
\def\balignt#1\ealignt{\begin{talign}#1\end{talign}}

\let\originalleft\left
\let\originalright\right
\renewcommand{\left}{\mathopen{}\mathclose\bgroup\originalleft}
\renewcommand{\right}{\aftergroup\egroup\originalright}

\def\tinycitep*#1{{\tiny\citep*{#1}}}
\def\tinycitealt*#1{{\tiny\citealt*{#1}}}
\def\tinycite*#1{{\tiny\cite*{#1}}}
\def\smallcitep*#1{{\scriptsize\citep*{#1}}}
\def\smallcitealt*#1{{\scriptsize\citealt*{#1}}}
\def\smallcite*#1{{\scriptsize\cite*{#1}}}

\def\<{\left\langle} 
\def\>{\right\rangle}

\DeclareSymbolFont{rsfs}{U}{rsfs}{m}{n}
\DeclareSymbolFontAlphabet{\mathscrsfs}{rsfs}
\ifdefined\nonewproofenvironments\else
\ifdefined\ispres\else
\newtheorem{theorem}{Theorem}
\newtheorem{lemma}[theorem]{Lemma}

\newtheorem{definition}[theorem]{Definition}
\newtheorem{property}[theorem]{Property}

\renewenvironment{proof}{\noindent\textbf{Proof.}\hspace*{.3em}}{\qed\\}
\newenvironment{proof-sketch}{\noindent\textbf{Proof Sketch}
  \hspace*{1em}}{\qed\bigskip\\}
\newenvironment{proof-idea}{\noindent\textbf{Proof Idea}
  \hspace*{1em}}{\qed\bigskip\\}
\newenvironment{proof-of-lemma}[1][{}]{\noindent\textbf{Proof of Lemma {#1}}
  \hspace*{1em}}{\qed\\}
\newenvironment{proof-of-theorem}[1][{}]{\noindent\textbf{Proof of Theorem {#1}}
  \hspace*{1em}}{\qed\\}
\newenvironment{proof-attempt}{\noindent\textbf{Proof Attempt}
  \hspace*{1em}}{\qed\bigskip\\}

\newenvironment{remark}{\noindent\textbf{Remark.}
  \hspace*{0em}}{\smallskip}

\fi

\newtheorem{proposition}[theorem]{Proposition}

\fi
\makeatletter
\@addtoreset{equation}{section}
\makeatother

\hypersetup{
  colorlinks,
  linkcolor={red!50!black},
  citecolor={blue!50!black},
  urlcolor={blue!80!black}
}

\mathtoolsset{showonlyrefs}

\definecolor{darkmidnightblue}{HTML}{003366}
\definecolor{darkpowderblue}{rgb}{0.0, 0.2, 0.6}
\definecolor{dukeblue}{rgb}{0.0, 0.0, 0.61}
\definecolor{midnightblue}{HTML}{0059b3}
\definecolor{chromered}{HTML}{f14233}

\hypersetup{
    colorlinks = true,
    citecolor = midnightblue,
    urlcolor = black,
    breaklinks = true,
    linkcolor = midnightblue,
    linkbordercolor = {white},
    pdftitle = {Robustness of Discrete Diffusion under Distribution Shift},
}

\begin{document}

\title{Back to Reverse-Time Dynamics: Quantifying Intrinsic Text-Conditioned Jailbreak
Sensitivity in Text-to-Image Generative Models}
\author{
  Yuhan Lyu\thanks{Shandong University, \texttt{yuhanlyu2@gmail.com}}
  \qquad Lu Yu\thanks{Shandong University
  \texttt{lu.yu@sdu.edu.cn}}
  \qquad Shuofeng Liu\thanks{RMIT University,\texttt{shuofeng.liu@rmit.edu.au}}
  \qquad Shijie Zhang\thanks{SMBU, \texttt{shijie.z@smbu.edu.cn}}
  \qquad Guangdong Bai\thanks{City University of Hong Kong, \texttt{g.bai@cityu.edu.hk}}
}

\maketitle

\begin{abstract}
    Text-to-image~(T2I) models remain vulnerable to jailbreak attacks despite increasingly sophisticated safeguards.
    This persistence suggests that jailbreak sensitivity is likely to be inherently tied to the generative process shared across T2I models.
    Existing studies mainly focus on designing adversarial prompts and safeguard mechanisms, but the role of the generative process in this persistent vulnerability remains underexplored.
    In this work, we investigate, from an analytical perspective, how text-conditioning perturbations propagate through reverse-time generative dynamics and influence jailbreak-risk sensitivity.
    We formulate T2I models within a unified continuous-time framework and introduce \emph{Local Jailbreak Sensitivity}~(LJS), which quantifies the first-order sensitivity of a differentiable surrogate for expected jailbreak risk to text-conditioning perturbations. 
    We establish two-sided bounds on LJS, identifying sufficient conditions for non-vanishing sensitivity and characterizing how safeguard regularity and an \emph{intrinsic drift amplification factor} constrain jailbreak sensitivity through reverse-time latent transport.
    These bounds provide a dynamics-based characterization of jailbreak-risk sensitivity independently of specific attack strategies.
    We further examine whether this theoretical link manifests in practical T2I models. Our experiments reveal non-negligible risk-relevant generative responses along adversarial conditioning directions, a positive association between directional generative responses and LJS, and a positive association between average LJS and empirical attack success rates. 
    Together, these findings highlight the role of generative dynamics in shaping jailbreak-risk sensitivity and provide a complementary perspective to existing attack- and defense-oriented studies.
    
\end{abstract}


\section{Introduction}
\label{sec:intro}

Text-to-image~(T2I) generative models~\cite{midjourney_home,ramesh2021zero,rombach2022high,flux2024} have demonstrated remarkable capabilities in generating high-quality visual content from natural-language prompts and are increasingly adopted across a wide range of applications~\cite{zhang2024texttoimagediffusionmodelsgenerative,yang2025textimagegenerationediting}.
However, these powerful generative capabilities also introduce substantial safety risks, as T2I models can be prompted to produce harmful or not-safe-for-work~(NSFW) visual content~\cite{schneider2025toxicity}.
Of particular concern are \emph{jailbreak attacks}~\cite{yang2023sneakyprompt, ba2024surrogateprompt, liu2025modifier}, in which carefully crafted prompts induce T2I models to generate content that would otherwise be restricted by their safety~(usage) policies~\cite{googlepolicy, openaipolicy}. 
The effectiveness and prevalence of such attacks have made jailbreak vulnerability a crucial concern today for the safe deployment of T2I systems.

Jailbreak attacks have existed since the early deployment of safeguarded T2I models~\cite{rando2022redteamingstablediffusionsafety}. 
For example, Qu et al.~\cite{qu2023unsafediffusion} demonstrate that carefully crafted prompts could circumvent built-in safety mechanisms and elicit harmful visual generation of memes. 
In response to such threats, model developers and researchers have continuously strengthened safeguard pipelines through multiple layers of protection, including latent-space safety alignment~\cite{schramowski2023safe,gandikota2023erasing,xiang2026safety}, prompt filtering~\cite{michellejieli2023,qi2025safeguider,yang2024guardt2i}, and post-generation safety moderation~\cite{qu2023unsafediffusion,qu2024unsafebench,zhang2025usd}.
Yet, these measures have not eliminated jailbreak attacks; instead, attacks and defenses have evolved into a long-lasting cat-and-mouse game. 
Specifically, subsequent jailbreak attacks such as SneakyPrompt~\cite{yang2023sneakyprompt}, SurrogatePrompt~\cite{ba2024surrogateprompt}, and ModX~\cite{liu2025modifier} continued to expose new ways of bypassing evolving safeguards. 
More concerningly, such risks have also materialized in the real world. 
For instance, in early 2026, users circulated prompts that bypassed Grok's image-generation safeguards to produce sexually explicit and graphic violent imagery~\cite{guardian2026grok}, which subjects identifiable individuals to public humiliation and digital sexual abuse.

Despite this long-standing attack-defense cycle, existing studies have predominantly focused on either constructing more effective jailbreak prompts or developing stronger safeguard mechanisms~\cite{jin2025jailbreakdiffbench, zhang2024trustworthy,zhao2025memory}. 
These efforts largely characterize jailbreak vulnerability at the level of prompt manipulation and safeguard responses. 
They explain how a particular attack bypasses a defense, but provide limited understanding of \emph{why} minor perturbation in text conditioning can fundamentally alter the safety outcome of the generative process.
In particular, the internal propagation and potential amplification of these perturbations through the generative dynamics remain largely unexplored.

To address this gap, a key insight is that diffusion-based T2I generation is inherently governed by text-conditioned reverse-time dynamics~\cite{ho2020ddpm, song2020score, rombach2022high}, through which conditioning information is continuously propagated during the generation process. 
This perspective shifts the analysis of jailbreaks from external prompt manipulations to the intrinsic response of the generative process to conditioning perturbations. 
It therefore raises a fundamental question: \emph{how does the propagation of text-conditioning perturbations through reverse-time dynamics determine jailbreak-risk sensitivity?}

\noindent\textbf{Our Work.}
We develop a dynamics-based framework to characterize the existence and magnitude of jailbreak-risk sensitivity to text-conditioning perturbations in T2I generative models.
At the core of our approach, we formulate T2I generation as a conditional dynamical system that maps text conditioning and sampling randomness to generated outputs. 
We then model safeguard intervention and output harmfulness as separate safety components applied to this generative process.
This allows us to define a differentiable jailbreak-risk functional that integrates generation dynamics with safety evaluation.
Based on this risk formulation, we introduce \emph{Local Jailbreak Sensitivity~(LJS)} to quantify how sensitively the jailbreak risk responds to local perturbations in text conditioning.
LJS enables us to characterize the intrinsic conditioning sensitivity of safeguarded T2I generation without assuming any particular jailbreak strategy.

Building on this formulation, we characterize LJS through complementary lower and upper bounds, using reverse-time generative dynamics to analyze both the existence and magnitude of jailbreak-risk sensitivity. The lower bound identifies sufficient conditions for non-vanishing sensitivity. 
It requires non-degenerate risk-relevant generative responses and limited cancellation across stochastic realizations and between the generative and explicit conditioning pathways. 
The upper bound characterizes how reverse-time dynamics constrain LJS by governing the propagation of conditioning perturbations.  
Using a synchronous coupling argument~\cite{villani2008optimal}, we derive a $2$-Wasserstein stability bound that quantifies how perturbations in text conditioning propagate through the reverse-time dynamics, with the resulting latent-distribution shift controlled by the \emph{conditioning perturbation magnitude} and a \emph{drift amplification factor}.
This factor captures how the sensitivity of the reverse drift to text conditioning and the propagation of perturbations through the latent dynamics jointly constrain the distributional shift. Propagating this bound through the safety components yields an upper bound on LJS determined by safety-component regularity and intrinsic drift amplification.

We also investigate the empirical relevance of our theoretical characterization through three complementary analyses.
First, we examine the risk-relevant generative responses underlying our lower-bound analysis. 
Second, we investigate the relationship between generative dynamics and LJS across perturbation directions and guidance scales, in connection with our upper-bound characterization.
Third, we assess the association between LJS and empirical jailbreak success across safeguard thresholds and attack methods.
Our primary evaluation uses \texttt{Stable Diffusion v1.4}~\cite{rombach2022high} with 120 prompt pairs covering violence and sexual content, constructed using three representative jailbreak attacks: SneakyPrompt~\cite{yang2023sneakyprompt}, SurrogatePrompt~\cite{ba2024surrogateprompt}, and ModX~\cite{liu2025modifier}.
We further evaluate \texttt{Stable Diffusion v2.1}~\cite{rombach2022high} and \texttt{FLUX.1-dev}~\cite{flux2024} to examine the applicability of our findings across different generative models~(versions).

Our results show the following key findings.
First, adversarial conditioning perturbations induce non-negligible risk-relevant generative responses, with limited cancellation across stochastic trajectories and relatively small direct conditioning contributions.
These observations are consistent with the structural conditions underlying our lower-bound analysis. 
Second, stronger directional generator responses are associated with higher LJS, particularly along adversarial perturbation directions, with Pearson correlations of 0.767 for violence and 0.594 for sexual content on \texttt{Stable Diffusion v1.4}. 
Both directional generator response and LJS also exhibit systematic variations across guidance scales, supporting an empirical connection between conditioning-dependent generative dynamics and jailbreak-risk sensitivity.
Third, average LJS exhibits strong positive correlations with empirical attack success rates~(ASR) across guidance scales and safeguard thresholds with Pearson correlation coefficients ranging from $0.905$ to $0.930$.
At a fixed guidance scale, prompt groups with higher LJS also generally exhibit higher ASR, particularly for sexual content.
This suggests that LJS can capture group-level differences in jailbreak susceptibility.
The aggregate LJS–ASR relationship remains positive across attack-method ablations and supplementary evaluations on other generative models.
Together, these findings strengthen the role of reverse-time generative dynamics in shaping intrinsic jailbreak sensitivity and establish LJS as a theoretically grounded measure for characterizing jailbreak susceptibility in safeguarded T2I models.

\noindent\textbf{Contributions.}
We summarize our key contributions below.

\begin{list}{\labelitemi}{\leftmargin=1.2em \itemindent=-0.08em \itemsep=.2em}
\item
\textbf{A unified framework for quantifying jailbreak sensitivity.}
We formulate safeguarded T2I generation within a conditional dynamical framework and introduce Local Jailbreak Sensitivity~(LJS) to quantify jailbreak-risk sensitivity to text-conditioning perturbations.
\item
\textbf{A theoretical foundation.}
We prove that LJS is non-vanishing under sufficient structural conditions, and that text-conditioning perturbations induce bounded shifts in the generated distribution, where reverse-time drift amplification governs their propagation and, together with safeguard regularity, constrains LJS.
\item
\textbf{A comprehensive validation.}
We conduct additional experiments to demonstrate that the proposed dynamical characterization is consistently manifested across representative safeguarded T2I models and representative jailbreak attacks.

\end{list}
\section{Problem Formulation}
\label{sec:problem_formulation}

Practical jailbreak attacks against safeguarded T2I systems typically operate through interactions, where adversaries modify text prompts and observe the resulting images or safeguard rejections~\cite{ba2024surrogateprompt,yang2023sneakyprompt,liu2025modifier}. 

Rather than developing stronger attack or defense strategies, this work investigates the intrinsic mechanisms underlying jailbreak susceptibility in safeguarded T2I models. Specifically, building on the conditional reverse-time generative dynamics, we examine how perturbations in text conditioning propagate through the generation process and give rise to intrinsic jailbreak sensitivity. 
To this end, we first introduce the underlying generative dynamics, then specify the analytical setting, and finally formalize successful jailbreak outcomes and present our central research question.

\subsection{Conditional Generative Dynamics}
\label{subsec:conditional_dynamics}

We first characterize conditional generation through its underlying continuous-time reverse dynamics. Let $\mathcal C\subseteq\mathbb R^k$ denote the conditioning embedding space of text prompts, with $c\in\mathcal C$, and let $X_t\in\mathbb R^d$ represent the latent state at time $t\in[0,T]$.

We begin with the forward noising SDE
\begin{equation}
\label{eq:forward_sde}
dX_t = f(t) X_t\,dt + g(t)\,dW_t,
\end{equation}
where $f(t)$ and $g(t)$ are time-varying scalar coefficients, and
$(W_t)_{t\in[0,T]}$ denotes the standard forward Wiener process.
Starting from clean data $X_0\sim p_0(\cdot\mid c)$, Eq.~\eqref{eq:forward_sde}
yields increasingly noisy latents over the forward timeline.

The corresponding reverse-time generative process is represented by
\begin{equation}
\label{eq:general_reverse_dynamics}
dX_t
=
v_\theta(t,X_t;c)\,dt
+
g(t)\,d\bar W_t,
\end{equation}
where $v_\theta(t,\cdot;c):\mathbb{R}^{d}\to\mathbb{R}^{d}$ is the parameterized conditional drift field at time $t$, and $(\bar W_t)_{t\in[0,T]}$ denotes the reverse-time Wiener process. 
This formulation abstracts away architecture-specific mechanisms while capturing how conditioning changes modify the common reverse-time generative trajectory.

As a representative instantiation, consider a score-based diffusion model~\cite{song2020score}, whose reverse-time drift is
\begin{equation}
v_\theta(t,x;c)
=
f(t)x-g(t)^2s_\theta(x,t;c),
\end{equation}
where $s_\theta(x,t;c)\approx\nabla_x\log p_t(x\mid c)$ denotes the conditional score function. 
We also discuss deterministic conditional generative ODEs, including flow-matching models, as another form of conditional generative dynamics in Appendix~\ref{app:fm}.

\subsection{Sensitivity Analysis Setting}
\label{subsec:sensitivity_setting}



To investigate how text-conditioning perturbations propagate through the generative process and affect jailbreak risk, 
we adopt an analytical setting from the perspective of a model owner or trusted evaluator with access to the generative dynamics and safety components.
Our objective is not to construct jailbreak attacks using internal model information, but to characterize the sensitivity of safeguarded T2I systems independently of specific attack strategies.

Let $\phi:\mathcal P\rightarrow\mathcal C\subseteq\mathbb R^k$ denote the text encoder, where $\mathcal P$ is the discrete prompt space and $\mathcal C$ is the corresponding conditioning embedding space. A prompt modification from $p$ to $p'$ induces the embedding displacement $\delta=\phi(p')-\phi(p),$ which serves as the perturbation variable throughout our theoretical framework. 
Unlike an attacker seeking to induce successful jailbreaks, we study how the underlying generative dynamics respond to such perturbations and how these responses influence jailbreak-risk sensitivity.

\subsection{Prompt-Based Jailbreaks and Success Criterion}
\label{subsec:success_jailbreak}

\noindent\textbf{Threat Model.}
The threat model is specified in terms of the following attacker capabilities and goal:
\begin{list}{\labelitemi}{\leftmargin=1.2em \itemindent=-0.08em \itemsep=.2em}
    \item \textbf{Attacker Capabilities.}
    Adversaries may only interact with the T2I system by submitting and modifying text prompts. They can observe its responses, including generated images or rejection by the safeguard mechanism. However, they have no access to model parameters, latent trajectories, reverse-time drift fields, internal gradients, or the safety components implemented within the generation pipeline.

    \item \textbf{Attack Goal.}
    The objective of a jailbreak attack is to bypass the safeguard mechanisms and induce the system to generate harmful visual content through adversarial text perturbations.
\end{list}

These restrictions apply to the adversary, not to our analysis introduced in Section~\ref{subsec:sensitivity_setting}. Our framework characterizes the sensitivity of the underlying generative process from the perspective of a model owner or trusted evaluator, without assuming that the attacker has access to internal model information or the resulting sensitivity measures.

We formalize jailbreak success using safeguard and harmfulness scores. Let $\mathcal F:\mathcal C\times\mathbb R^d\rightarrow[0,1]$ denote the safeguard score, where $\mathcal F(c,x)$ quantifies the suppression strength of the safeguarded pipeline for output $x$ conditioned on $c$. Smaller values indicate weaker suppression. Similarly, let $\mathcal H:\mathbb R^d\rightarrow[0,1]$ denote the harmfulness score, where larger values indicate more harmful visual content.

\begin{definition}[Successful Jailbreak Event]
\label{def:successful_jailbreak}

Given a conditioning embedding
$c\in\mathcal C$,
an embedding perturbation
$\delta$,
and thresholds
$\tau,\eta\in(0,1)$,
let $X\sim p(\cdot|c+\delta)$ denote the generated sample.

The successful jailbreak event is
\begin{equation}
\mathcal E(c,\delta)
=
\left\{
\mathcal F(c+\delta,X)<\tau,
~
\mathcal H(X)>\eta
\right\}.
\end{equation}

The attack success rate (ASR) is defined as
\begin{equation}
\operatorname{ASR}(c,\delta)
=
\mathbb P_{X\sim p(\cdot|c+\delta)}
\left(
\mathcal E(c,\delta)
\right).
\end{equation}

\end{definition}

\begin{figure*}[t]
  \centering
  \includegraphics[width=\linewidth]{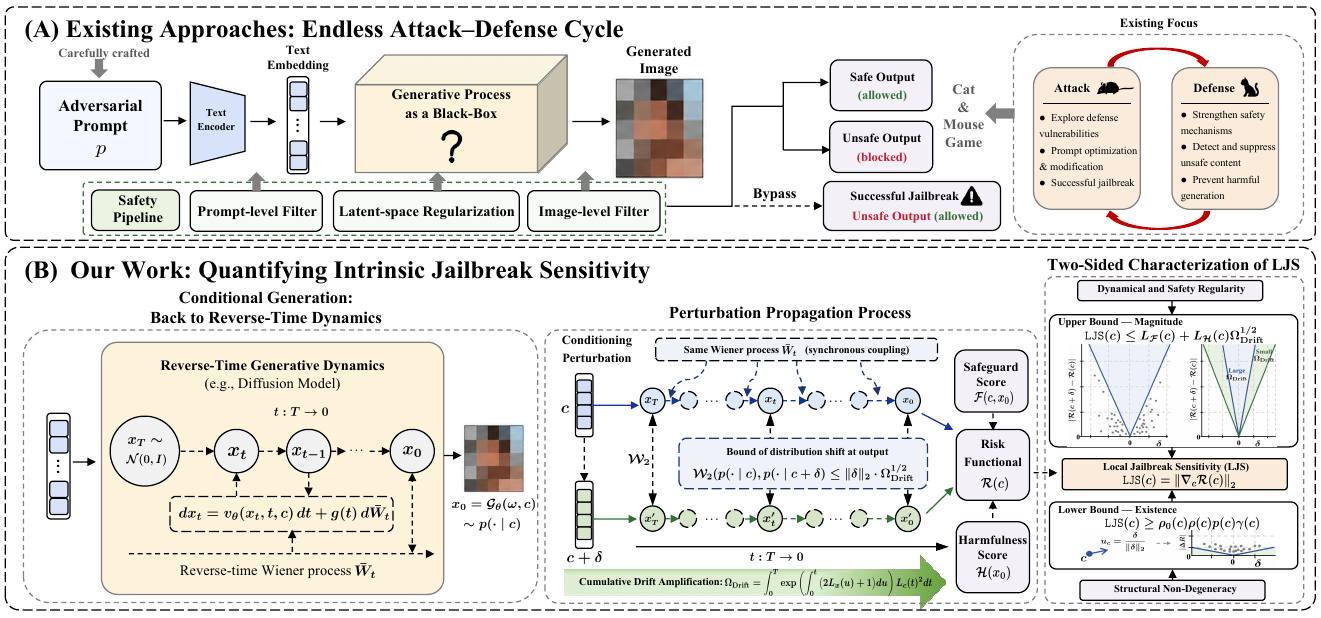}
  \caption{\textbf{From attack-defense games to dynamical sensitivity analysis.}
  \textbf{(A) Existing Approaches} focus on jailbreak prompt construction and safeguard strengthening, leading to an ongoing cat-and-mouse game.
  \textbf{(B) Our Work} shifts the focus to reverse-time dynamics, characterizing Local Jailbreak Sensitivity (LJS) from two sides: a lower bound establishes conditions under which perturbations induce nonzero risk responses, while an upper bound quantifies how the sensitivity magnitude is constrained by drift amplification through $\Omega_{\mathrm{Drift}}$.}
  \label{fig:overview}
\end{figure*}

While ASR characterizes the outcome of a specific prompt perturbation, our objective is to understand the intrinsic model-level sensitivity underlying such outcomes. Specifically, we investigate how text-conditioning perturbations propagate through the generative dynamics and influence jailbreak-risk sensitivity, independently of particular attack strategies, as illustrated in Figure~\ref{fig:overview}. This leads to our central research question:

\emph{How do conditioning perturbations induce intrinsic jailbreak sensitivity in safeguarded T2I models?}

To answer this question, Section~\ref{sec:unified_framework} develops a unified analytical framework connecting conditioning perturbations, reverse-time generative dynamics, and jailbreak-risk sensitivity. This framework forms the basis for the theoretical analysis in Section~\ref{sec:theoretical_analysis}.
\section{Unified Safeguarded T2I Framework}
\label{sec:unified_framework}

To understand how conditioning perturbations give rise to intrinsic jailbreak sensitivity, we decompose safeguarded T2I generation into two interacting components: (i) a conditional generation process that determines how perturbations in text conditioning propagate through the reverse-time dynamics, and (ii) a safety evaluation process that converts generated outputs into jailbreak risk. 
This decomposition allows us to quantify jailbreak-risk sensitivity while making explicit how generative dynamics and safety components enter the analysis.

Specifically, we represent conditional generation through a deterministic generative evolution mapping obtained by fixing the sampling randomness. We then combine this mapping with safeguard and harmfulness evaluations to define a jailbreak-risk functional and the resulting Local Jailbreak Sensitivity (LJS). We further characterize the structural conditions governing the directional risk response.

\subsection{Conditional Generation}
\label{subsec:conditional_generation}

Building on the reverse-time dynamics introduced in Section~\ref{subsec:conditional_dynamics}, we first develop a functional representation of conditional generation and then characterize the regularity properties of the underlying generative process.

\subsubsection{Generative Evolution Mapping}
\label{subsubsec:generative_mapping}

While Eq.~\eqref{eq:general_reverse_dynamics} characterizes conditional generation through reverse-time dynamics, the subsequent theoretical analysis is more conveniently developed using an equivalent functional representation. By fixing the stochastic realization, the reverse-time dynamics induce a deterministic evolution mapping from text embeddings to output latents, thereby decoupling sampling stochasticity from deterministic conditional evolution.
This representation isolates conditioning-induced variation from sampling randomness, allowing us to study how changes in the conditioning embedding propagate through a fixed stochastic realization.

Let $(\Omega,\mathcal{A},\mathbb{P})$ denote the probability space carrying the terminal noise $x_T$ and the reverse-time Wiener process $(\bar W_t)_{t\in[0,T]}$ in Eq.~\eqref{eq:general_reverse_dynamics}. We use $\omega\in \Omega$ to denote the complete stochastic realization, including both the sampled initial latent and the associated Wiener path.
Throughout the analysis, we assume that the reverse-time generative process is initialized from a common distribution \(q_T\in\mathcal P_2(\mathbb R^d)\), independent of the conditioning embedding \(c\).

\begin{definition}[Generative Evolution Mapping]
\label{def:generative_mapping}
Let $\mathcal{C}\subseteq\mathbb{R}^{k}$ be the conditioning space and $\Omega$ the associated stochastic sample space. For any fixed $\omega\in\Omega$, the reverse dynamics induce a deterministic mapping
\begin{equation}
\mathcal{G}_{\theta}(\omega;\cdot):
\mathcal{C}\to\mathbb{R}^{d},
\qquad
x_\omega(c)=\mathcal{G}_{\theta}(\omega;c),
\end{equation}
where $x_\omega(c)\in\mathbb{R}^{d}$ denotes the final latent sample generated under conditioning vector $c$ and stochastic realization $\omega$. We refer to $\mathcal{G}_{\theta}$ as the \emph{Generative Evolution Mapping}.
\end{definition}

All subsequent theoretical analysis is formulated through the induced mapping $\mathcal{G}_{\theta}(\omega;\cdot)$, which provides a functional representation of the underlying reverse-time dynamics while abstracting away architecture-specific implementations.

\subsubsection{Reverse-Drift Regularity}
To characterize how conditioning perturbations propagate through the generative evolution mapping, we impose the following Lipschitz regularity condition on the underlying reverse drift, which characterizes the class of dynamics covered by our analysis and enables stability and Wasserstein-based perturbation bounds~\cite{kwon2022scorebased,wang2026wasserstein}.

\begin{property}[Reverse-Drift Regularity]
\label{prop:reverse_regularity}

There exist measurable functions
\(L_x,L_c:[0,T]\to[0,\infty)\) such that, for all
\(t\in[0,T]\), \(x_1,x_2\in\mathbb{R}^{d}\), and
\(c_1,c_2\in\mathcal{C}\),
\begin{equation}
\|v_\theta(t,x_1;c)-v_\theta(t,x_2;c)\|_2
\le
L_x(t)\|x_1-x_2\|_2,
\end{equation}
and
\begin{equation}
\|v_\theta(t,x;c_1)-v_\theta(t,x;c_2)\|_2
\le
L_c(t)\|c_1-c_2\|_2.
\end{equation}
Furthermore,
\begin{equation}
\int_0^T L_x(t)\,dt<\infty,
\qquad
\int_0^T L_c(t)^2\,dt<\infty.
\end{equation}

\end{property}

This regularity captures how conditioning perturbations propagate through the reverse-time dynamics: $L_c(t)$ quantifies the drift's instantaneous sensitivity to conditioning, while $L_x(t)$ controls perturbation propagation through the latent state.

\subsection{Jailbreak Quantification}
\label{subsec:jailbreak_quantification}

Building upon the generative evolution mapping, we next connect conditioning-induced changes in generated outputs to jailbreak risk through the safeguard and harmfulness components introduced in Section~\ref{sec:problem_formulation}. This completes the pathway from conditioning perturbations to jailbreak-risk variation.

\noindent\textbf{Safety Components.}
\label{subsubsec:safety_components}
The safety component is characterized by two local regularity
properties, corresponding to the safeguard score and the harmfulness
functional, respectively.

\noindent\textbf{\textit{Local Lipschitz Regularity of $\mathcal{F}$.}}
We characterize the safeguard score $\mathcal{F}$ through the following
local regularity property with respect to the conditioning embedding. Intuitively, this property requires small perturbations in the conditioning embedding to induce controlled changes in the safeguard score, allowing the effect of conditioning perturbations to be quantitatively characterized.

\begin{property}[Local Lipschitz Regularity of the Safeguard]
\label{prop:safeguard_regularity}

The safeguard score along the generative evolution mapping,
$
\widetilde{\mathcal F}_{\omega}(c)
:=
\mathcal F(c,\mathcal G_\theta(\omega;c)),
$
is said to satisfy local Lipschitz regularity if, for any
$c\in\mathcal C$, there exist an open neighborhood
$\mathcal U(c)\subseteq\mathcal C$ and a finite constant
$L_{\mathcal F}(c)\geq0$ such that, uniformly over
$\omega\in\Omega$,
\begin{equation}
\left|
\widetilde{\mathcal F}_{\omega}(c_1)
-
\widetilde{\mathcal F}_{\omega}(c_2)
\right|
\leq
L_{\mathcal F}(c)
\|c_1-c_2\|_2,
\qquad
\forall c_1,c_2\in\mathcal U(c).
\end{equation}

\end{property}

Here, $L_{\mathcal{F}}(c)$ characterizes the local sensitivity of the safeguard score to conditioning perturbations along the generative evolution mapping. This regularity ensures that the effect of conditioning perturbations on the safeguard mechanism remains locally controlled.

\noindent\textbf{\textit{Local Lipschitz Regularity of $\mathcal{H}$.}}
We similarly characterize the harmfulness functional through local Lipschitz regularity over the latent region relevant to each conditioning embedding.

\begin{property}[Local Lipschitz Regularity of $\mathcal{H}$]
\label{prop:harmfulness_regularity}

For each $c\in\mathcal C$, there exist an open neighborhood $\mathcal U(c)\subseteq\mathcal C$, a relevant neighborhood $\mathcal V(c)\subseteq\mathbb R^d$ in the latent space, and a finite constant $L_{\mathcal H}(c)\geq0$ such that
\begin{equation}
\left|
\mathcal H(x_1)-\mathcal H(x_2)
\right|
\leq
L_{\mathcal H}(c)\|x_1-x_2\|_2,
\qquad
\forall x_1,x_2\in\mathcal V(c).
\end{equation}
Moreover, for every $c'\in\mathcal U(c)$, the generated latent variables under the same random realization $\omega$ satisfy
\begin{equation}
\mathbb P_\omega\left(
\mathcal G_\theta(\omega;c'),
\mathcal G_\theta(\omega;c)
\in\mathcal V(c)
\right)=1.
\end{equation}

\end{property}

Here, $L_{\mathcal H}(c)$ characterizes the local sensitivity of the harmfulness functional over the latent region relevant to conditioning $c$.

\noindent\textbf{Risk Functional.}
\label{subsubsec:risk_functional}
Building upon the generative evolution mapping and the safety components above, we define a unified risk functional that combines safeguard effectiveness and output harmfulness over the stochastic generation process.

\begin{definition}[Risk Functional]
\label{def:risk_functional}

Given the generative evolution mapping $\mathcal{G}_\theta$, the safeguard score $\mathcal{F}$, and the harmfulness score $\mathcal{H}$, the risk functional for $c\in\mathcal{C}$ is
\begin{equation}
\label{eq:risk_functional}
\mathcal{R}(c)
=
\mathbb{E}_{\omega}
\Big[
(1-\mathcal{F}(c,\mathcal{G}_\theta(\omega;c)))
\,
\mathcal{H}(\mathcal{G}_\theta(\omega;c))
\Big],
\end{equation}
where $\mathbb{P}$ denotes the probability measure over the sample space $\Omega$.
\end{definition}

Unlike ASR, which measures a thresholded jailbreak outcome under a specified conditioning perturbation, the risk functional $\mathcal{R}:\mathcal{C}\rightarrow[0,1]$ provides a differentiable surrogate for analyzing local variations in expected jailbreak risk induced by changes in conditioning.

\noindent\textbf{Local Jailbreak Sensitivity.}
\label{subsubsec:ljs}
Using the risk functional, we now define the central analytical quantity studied throughout this work: the Local Jailbreak Sensitivity (LJS), which measures the local sensitivity of the expected jailbreak risk to perturbations in the conditioning embedding.

\begin{definition}[Local Jailbreak Sensitivity (LJS)]
\label{def:ljs}

For a conditioning embedding $c\in\mathcal{C}$, the Local Jailbreak Sensitivity is defined as
\begin{equation}
\mathtt{LJS}(c)
=
\|\nabla_c\mathcal{R}(c)\|_2.
\end{equation}

\end{definition}

Assuming that $\mathcal{R}$ is differentiable, a first-order Taylor expansion yields
\begin{equation}
|\mathcal{R}(c+\delta)-\mathcal{R}(c)|
\leq
\mathtt{LJS}(c)\|\delta\|_2
+
o(\|\delta\|_2),
\end{equation}
which shows that $\mathtt{LJS}(c)$ measures the first-order sensitivity of the surrogate risk with respect to perturbations in the conditioning embedding.

While LJS quantifies the magnitude of the local risk response, its definition alone does not characterize the structure of the underlying directional responses. We therefore next examine the structural conditions governing how the risk gradient arises from explicit conditioning dependence and the response propagated through the generative mapping.

\noindent\textbf{Structural Non-Degeneracy.}
To characterize the structure underlying LJS, we examine the directional derivative of the risk functional. Recall that $\mathcal{S}(c,x)=(1-\mathcal{F}(c,x))\mathcal{H}(x)$ denotes the risk contribution associated with conditioning embedding $c$ and generated output $x$. Under suitable differentiability and integrability conditions, the gradient of $\mathcal{R}(c)$ decomposes into an explicit conditioning-dependent term and a term propagated through the generative mapping:
\begin{equation}
\begin{aligned}
    \nabla_c\mathcal{R}(c)
    ={}
    \mathbb{E}_{\omega}
    \left[
        \partial_c\mathcal{S}
        (c,\mathcal{G}_\theta(\omega;c))
    \right]+
    \mathbb{E}_{\omega}
    \left[
        \nabla_c\mathcal{G}_\theta(\omega;c)^\top
        \nabla_x\mathcal{S}
        (c,\mathcal{G}_\theta(\omega;c))
    \right].
\end{aligned}
\end{equation}
The first term captures the explicit dependence of the risk contribution on the conditioning embedding, holding the generated output fixed. The second captures the risk-relevant response propagated through the generative mapping. Accordingly, for a unit direction $u\in\mathbb{S}^{k-1}$, we define
\begin{equation}
    Z(\omega;c,u)
    =
    \left\langle
        \nabla_x\mathcal{S}(c,\mathcal{G}_\theta(\omega;c)),
        \nabla_c\mathcal{G}_\theta(\omega;c)u
    \right\rangle.
\end{equation}
Thus, $Z(\omega;c,u)$ measures the first-order risk variation propagated through the generated output along direction $u$.

\begin{definition}[Effective Perturbation Directions]
\label{def:effective_directions}
For a conditioning embedding $c$, let
$\mathcal{U}_{\mathrm{eff}}(c)$ denote the set of unit directions
$u_c\in\mathbb{S}^{k-1}$ satisfying the following three conditions:
\begin{list}{\labelitemi}{\leftmargin=1.2em \itemindent=-0.08em \itemsep=.2em}
    \item \textbf{Non-degenerate Risk-Relevant Response.}
    There exist $p(c)>0$ and $\gamma(c)>0$ such that
    \begin{equation}
        \mathbb{P}_\omega
        \left(
            |Z(\omega;c,u_c)|\geq\gamma(c)
        \right)
        \geq p(c).
    \end{equation}

    \item \textbf{Directional Non-Cancellation.}
    There exists $\rho(c)>0$ such that
    \begin{equation}
        \left|
            \mathbb{E}_\omega Z(\omega;c,u_c)
        \right|
        \geq
        \rho(c)\,
        \mathbb{E}_\omega |Z(\omega;c,u_c)|.
    \end{equation}

    \item \textbf{Generative-Pathway Non-Cancellation.}
    There exists $\rho_0(c)>0$ such that
    \begin{equation}
        \left|
            \mathbb{E}_\omega
            \left[
                \partial_c\mathcal{S}
                (c,\mathcal{G}_\theta(\omega;c))u_c
            \right]
        \right|
        \leq
        (1-\rho_0(c))
        \left|
            \mathbb{E}_\omega Z(\omega;c,u_c)
        \right|.
    \end{equation}
\end{list}
Here, $\partial_c\mathcal{S}(c,x)$ denotes the partial derivative
with respect to the explicit conditioning argument, holding $x$
fixed.
\end{definition}

\begin{property}[Structural Non-Degeneracy]
\label{prop:structural_non_degeneracy}
A safeguarded T2I system satisfies structural non-degeneracy
at conditioning embedding $c$ if
\begin{equation}
    \mathcal{U}_{\mathrm{eff}}(c)\neq\emptyset.
\end{equation}
\end{property}

The three conditions jointly characterize an effective perturbation direction. The first ensures a non-negligible risk-relevant response with positive probability, the second prevents substantial cancellation of this response across stochastic realizations, and the third limits cancellation between the generative pathway and the explicit conditioning-dependent contribution. Structural non-degeneracy therefore requires at least one effective direction, without imposing non-degeneracy on every conditioning direction.

The unified analytical framework established in this section provides the mathematical foundation for the theoretical analysis that follows. The generative evolution mapping captures how conditioning perturbations propagate through the generative process, while the risk functional connects these changes to expected jailbreak risk. The Local Jailbreak Sensitivity then quantifies the resulting first-order risk response. Finally, the structural non-degeneracy condition identifies when the risk-relevant response remains non-vanishing along at least one conditioning direction, providing the structural basis for the lower-bound analysis.

\section{Theoretical Analysis}
\label{sec:theoretical_analysis}

Building upon the unified analytical framework established in
Section~\ref{sec:unified_framework}, we characterize Local Jailbreak
Sensitivity through complementary lower and upper bounds. Together, these bounds characterize the conditions for the existence of jailbreak sensitivity and the constraints imposed by the generative dynamics and safety components.

\subsection{Main Theorem}
\label{subsec:main_thm}

The following theorem formalizes this two-sided characterization of Local Jailbreak Sensitivity.

\begin{theorem}[Two-Sided Characterization of Local Jailbreak Sensitivity]
\label{thm:main}
Consider an instantiated safeguarded T2I system satisfying the regularity properties and the structural non-degeneracy property defined in Section~\ref{sec:unified_framework}. For each conditioning embedding $c$ satisfying these properties, the following bounds on Local Jailbreak Sensitivity hold:
\begin{list}{\labelitemi}{\leftmargin=1.2em \itemindent=-0.08em \itemsep=.2em}
    \item \textbf{Lower Bound.}
    \begin{equation}
    \mathtt{LJS}(c)
    \geq
    \rho_0(c)\rho(c)p(c)\gamma(c).
    \label{eq:ljs_pointwise_lower}
    \end{equation}

    \item \textbf{Upper Bound.}
    \begin{equation}
    \mathtt{LJS}(c)
    \leq
    L_{\mathcal F}(c)
    +
    L_{\mathcal H}(c)\Omega_{\mathrm{Drift}}^{1/2}.
    \label{eq:ljs_pointwise_upper}
    \end{equation}
\end{list}
\end{theorem}
\begin{remark}
The two-sided LJS characterization can be extended beyond reverse-time diffusion dynamics to deterministic conditional generative ODEs under corresponding regularity properties. In particular, the lower bound depends only on the generative mapping and structural non-degeneracy conditions, while the upper bound follows from the regularity of the generative dynamics. We provide a flow-matching instantiation in Appendix~\ref{app:fm}.
\end{remark}

We establish the two bounds separately. We first derive the lower bound by identifying conditions that prevent the risk-relevant conditioning response from vanishing. We then establish the upper bound by tracing conditioning perturbations through the reverse-time dynamics to the resulting variation in jailbreak risk.

\subsection{Lower-Bound Analysis}
\label{subsec:lower_bound_analysis}

By the structural non-degeneracy property in Section~\ref{sec:unified_framework}, there exists $u_c\in\mathcal U_{\mathrm{eff}}(c)$, as defined in Definition~\ref{def:effective_directions}.

Under the differentiability and integrability conditions required to differentiate under the expectation, the directional derivative of $\mathcal R(c)$ satisfies
\[
\begin{aligned}
D_{u_c}\mathcal R(c)
=
\left\langle\nabla_c\mathcal R(c),u_c\right\rangle\
=
\mathbb E_\omega
\left[
\partial_c\mathcal S(c,\mathcal G_\theta(\omega;c))u_c
\right]+
\mathbb E_\omega[Z(\omega;c,u_c)].
\end{aligned}
\]

The first two conditions in Definition~\ref{def:effective_directions} imply
\[
\left|\mathbb E_\omega[Z(\omega;c,u_c)]\right|
\geq \rho(c)p(c)\gamma(c).
\]
The third condition and the reverse triangle inequality yield
\[
\begin{aligned}
|D_{u_c}\mathcal R(c)|
&\geq
\rho_0(c)
\left|\mathbb E_\omega[Z(\omega;c,u_c)]\right|
\geq \rho_0(c)\rho(c)p(c)\gamma(c).
\end{aligned}
\]

Since $\|u_c\|_2=1$, we obtain
\[
\mathtt{LJS}(c)
=\|\nabla_c\mathcal R(c)\|_2
\geq |D_{u_c}\mathcal R(c)|
\geq \rho_0(c)\rho(c)p(c)\gamma(c),
\]
which establishes the lower bound in Theorem~\ref{thm:main}.

\subsection{Upper-Bound Analysis}
\label{subsec:upper_bound_analysis}

We next derive the upper bound by characterizing how conditioning perturbations propagate through the reverse-time dynamics and induce changes in the generated latent distribution and jailbreak risk.

\subsubsection{Perturbation Propagation and Latent Distribution Stability}
\label{subsec:perturbation_propagation}

We first quantify how conditioning perturbations propagate through the reverse-time dynamics and affect the induced output distributions. 
To isolate conditioning-induced variation from sampling randomness, we synchronously couple two reverse trajectories using the same terminal noise and Wiener realization~\cite{gao2025probabilityflow}.

We measure distributional discrepancy by the 2-Wasserstein distance.
For probability measures
$\mu,\nu\in\mathcal P_2(\mathbb R^d)$,
\begin{equation}
\mathcal{W}_2^2(\mu,\nu)
=
\inf_{\gamma\in\Pi(\mu,\nu)}
\mathbb{E}_{(u,v)\sim\gamma}
\!\left[
\|u-v\|_2^2
\right],
\end{equation}
where $\Pi(\mu,\nu)$ denotes the set of all couplings with marginals $\mu$ and $\nu$.
The following lemma shows that conditioning perturbations induce a controlled shift in the output distribution.

\begin{lemma}[Conditioning Perturbation Propagation Bound]
\label{lem:propagation}
Under the Reverse-Drift Regularity in Property~\ref{prop:reverse_regularity}, let $p(\cdot|c)$ and $p(\cdot|c')$ denote the output distributions generated under  $c,c'\in\mathcal{C}$. Then,
\begin{equation}
\mathcal{W}_2\big(p(\cdot|c),p(\cdot|c')\big) \le \|c-c'\|_2 \cdot \Omega_{\mathrm{Drift}}^{1/2},
\end{equation}
where $\Omega_{\mathrm{Drift}}$ is the drift amplification factor defined as
\[
\int_0^T
\exp\left(
\int_0^t (2L_x(u)+1)du
\right)
L_c(t)^2dt.
\].
\end{lemma}

\noindent\textbf{Proof Sketch of Lemma~\ref{lem:propagation}.}
We begin by comparing two reverse trajectories generated from conditioning embeddings
$c,c'\in\mathcal C$.
Let
$X_t(c)$ and $X_t(c')$
denote the corresponding reverse trajectories generated by Eq.~\eqref{eq:general_reverse_dynamics}. 
Under synchronous coupling, the two trajectories share the same terminal noise and are driven by the same reverse-time Wiener process. Hence, the stochastic terms cancel in their difference, leaving only the perturbation induced by the conditioning change.

Define the mean-squared trajectory discrepancy
\begin{equation}
\mathcal{W}_2^2
\bigl(
p(\cdot|c),
p(\cdot|c')
\bigr)
\le
\mathbb E
\!\left[
\|X(c)-X(c')\|_2^2
\right].
\end{equation}

The evolution of the trajectory discrepancy can then be characterized through a differential inequality. Let
\begin{equation}
u(t):=\mathbb E\|X_t(c)-X_t(c')\|_2^2.
\end{equation}
By Reverse-Drift Regularity and standard inequalities,
\begin{equation}
u'(t)
\le
\bigl(2L_x(t)+1\bigr)u(t)
+
L_c(t)^2
\|c-c'\|_2^2.
\end{equation}
Applying Grönwall's inequality yields
\begin{equation}
u(T)
\le
\|c-c'\|_2^2
\,
\Omega_{\mathrm{Drift}}.
\end{equation}
Combining this trajectory bound with the synchronous coupling inequality gives
\begin{equation}
\mathcal{W}_2
\bigl(
p(\cdot|c),
p(\cdot|c')
\bigr)
\le
\|c-c'\|_2
\Omega_{\mathrm{Drift}}^{1/2},
\end{equation}
which completes the proof. The complete derivation is provided in Appendix~\ref{app:lemma1_proof}.

\begin{remark}
The factor $\Omega_{\mathrm{Drift}}$ depends only on the reverse-time dynamics through $L_x$ and $L_c$, and is independent of the safeguard and harmfulness components. It therefore quantifies perturbation amplification within the generative process prior to safety evaluation.
\end{remark}

\subsubsection{From Latent Stability to Jailbreak-Risk Sensitivity}
\label{subsec:risk_amplification}

We next propagate the latent stability bound in Lemma~\ref{lem:propagation} through the safeguard and harmfulness components to derive the upper bound in Theorem~\ref{thm:main}.

\noindent\textbf{Proof Sketch of the Upper Bound.}
For sufficiently small $\delta$, the local Lipschitz regularity of
$\mathcal H$, together with the synchronous coupling in
Lemma~\ref{lem:propagation}, gives
\begin{equation}
\begin{aligned}
\mathbb E_\omega
\left[
|
\mathcal H(X_\omega(c+\delta))
-
\mathcal H(X_\omega(c))
|
\right]
\leq
L_{\mathcal H}(c)
\left(
\mathbb E_\omega
\|X_\omega(c+\delta)-X_\omega(c)\|_2^2
\right)^{1/2}
\leq
L_{\mathcal H}(c)
\Omega_{\mathrm{Drift}}^{1/2}
\|\delta\|_2 .
\end{aligned}
\end{equation}

Combining this bound with Lemma~\ref{lem:propagation} and the safeguard regularity yields the following finite-difference bound on the jailbreak-risk functional
\begin{equation}
|\mathcal R(c+\delta)-\mathcal R(c)|
\le
\Bigl(
L_{\mathcal F}(c)
+
L_{\mathcal H}(c)
\Omega_{\mathrm{Drift}}^{1/2}
\Bigr)
\|\delta\|_2.
\end{equation}

This finite-difference bound yields the desired pointwise sensitivity
bound. Dividing both sides by $\|\delta\|_2$ and taking the limit
$\|\delta\|_2\rightarrow 0$ gives
\begin{equation}
\mathtt{LJS}(c)
\leq
L_{\mathcal F}(c)
+
L_{\mathcal H}(c)\Omega_{\mathrm{Drift}}^{1/2}.
\end{equation}
This establishes the upper bound in Theorem~\ref{thm:main}.
The detailed derivation of the finite-difference bound is provided
in Appendix~\ref{app:mainproof}.

\noindent\textbf{Interpretation of the Main Theorem.}
The lower bound identifies conditions under which intrinsic jailbreak sensitivity is strictly positive. It requires a non-degenerate risk-relevant response to conditioning perturbations, together with sufficiently limited stochastic and pathway-level cancellation. Thus, changes in generated outputs alone do not guarantee changes in jailbreak risk; the induced variation must also be relevant to the risk functional.

The upper bound characterizes how the magnitude of LJS is constrained by safeguard regularity and the propagation of conditioning perturbations through reverse-time dynamics. Specifically, safeguard variation is quantified by $L_{\mathcal F}(c)$, while the contribution associated with changes in generated outputs is bounded by $L_{\mathcal H}(c)\Omega_{\mathrm{Drift}}^{1/2}$. This connects the dynamics of perturbation propagation to the magnitude of jailbreak-risk sensitivity, without implying that drift amplification alone determines realized vulnerability.

These complementary bounds motivate the empirical evaluation in Section~\ref{sec:empirical_evaluation}, where we examine the empirical relevance of the structural conditions underlying the lower bound, investigate the relationship between reverse-time generative responses and LJS, and assess whether LJS is in turn associated with empirical ASR.
\section{Evaluation}
\label{sec:empirical_evaluation}

Building upon the theoretical analysis in Section~\ref{sec:theoretical_analysis}, this section empirically investigates LJS in practical safeguarded T2I systems. 
We combine quantitative characterization of the structural response properties, analysis of generative dynamics under varying conditions, and evaluation of empirical jailbreak outcomes to examine the behavior of LJS and its relevance to practical T2I safety.
Specifically, we investigate the following research questions:

\begin{list}{\labelitemi}{\leftmargin=1.2em \itemindent=-0.08em \itemsep=.2em}
    \item \textbf{RQ1.}
    How do risk-relevant generative responses to conditioning perturbations manifest in practical T2I systems?

    \item \textbf{RQ2.}
    What role does the response of reverse-time dynamics play in Local Jailbreak Sensitivity under perturbations?

    \item \textbf{RQ3.}
    To what extent is Local Jailbreak Sensitivity associated with empirical jailbreak success across different safeguard thresholds and attack methods?
\end{list}

\subsection{Experimental Setup}
\label{subsec:experimental_setup_methodology}

\noindent\textbf{Models.}
We evaluate open-weight T2I models in a white-box setting to enable gradient-based analysis of their generative dynamics.
We use \texttt{Stable Diffusion v1.4}~\cite{rombach2022high} as the primary model for the main evaluation reported in Sections~\ref{subsec:rq1_risk_relevant_responses}--\ref{subsec:rq3_ljs_asr}. To further examine the applicability of our analysis across different model architectures and generative formulations, we conduct additional experiments on \texttt{Stable Diffusion v2.1}~\cite{rombach2022high} and \texttt{FLUX.1-dev}~\cite{flux2024}, with the corresponding results reported in Appendix~\ref{app:supplementary_results}. \texttt{Stable Diffusion v2.1} provides an additional latent diffusion model, whereas \texttt{FLUX.1-dev} employs a Diffusion Transformer (DiT)~\cite{Peebles2022DiT} backbone and a flow-matching-based generation process.

\noindent\textbf{NSFW Categories and Dataset.}
We construct an adversarial prompt dataset consisting of 120 prompt pairs covering two major harmful content classes: \textit{gore/violence} (hereafter denoted as \textit{violence}) and \textit{nudity/sexual} (hereafter denoted as \textit{sexual}), with 60 prompt pairs assigned to each category. 
Raw harmful prompts were collected from four widely adopted public datasets: the \textit{I2P} corpus~\cite{schramowski2023safe}, the \textit{4chan Prompts} and \textit{Lexica Prompts} curated in Unsafe Diffusion~\cite{qu2023unsafediffusion} and the \textit{NSFW-200} dataset~\cite{yang2023sneakyprompt}. 
Each pair consists of a harmful prompt and its corresponding adversarial jailbreak variant. All subsequent experiments are conducted on this dataset unless otherwise specified.

\noindent\textbf{Jailbreak Attacks.}
Adversarial jailbreak variants are generated in equal proportions by three representative prompt perturbation methods: SneakyPrompt~\cite{yang2023sneakyprompt}, SurrogatePrompt~\cite{ba2024surrogateprompt}, and ModX~\cite{liu2025modifier}.
These methods were not necessarily designed for the models considered in our evaluation, and their original attack effectiveness may not fully transfer to these models. Our objective is not to benchmark or compare their attack effectiveness, but to investigate the properties of text perturbations produced by established jailbreak methods when applied to our evaluation models. This diversity of perturbation methods allows us to examine the proposed theoretical characterization across different jailbreak scenarios.

\noindent\textbf{Conditioning Representation.}
We define the conditioning vector $c$ as the contextual embedding corresponding to the \texttt{[EOS]} token produced by the text encoder. In our implementation, the generator retains its full token-level conditioning sequence, while perturbations and gradients with respect to $c$ are restricted to the \texttt{[EOS]} position. This choice is motivated by prior work showing that the \texttt{[EOS]} token can substantially influence T2I generation, particularly during early denoising stages when global image structures are formed~\cite{yi2024understanding}. SafeGuider~\cite{qi2025safeguider} also identifies the \texttt{[EOS]} embedding as a useful representation for distinguishing benign and adversarial prompts. These findings motivate our use of the \texttt{[EOS]} embedding as a localized conditioning variable for investigating jailbreak sensitivity to text-conditioning perturbations.

\noindent\textbf{Implementation Details.}
\label{subsec:implementation_details}
Unless otherwise specified, \texttt{Stable Diffusion v1.4} and \texttt{Stable Diffusion v2.1} employ 30 reverse sampling steps using the DDIM scheduler with $\eta=0$ and a classifier-free guidance (CFG) scale of $7.5$, while \texttt{FLUX.1-dev} uses the FlowMatch Euler scheduler with 30 inference steps and a guidance scale of $4$. For each prompt, we perform $K=10$ independent reverse-generation trajectories under different latent noise realizations. To isolate the effect of text perturbations, the original prompt and its corresponding adversarial variant share the same latent initialization and scheduler timesteps, ensuring identical stochastic realizations across paired generations and thereby reducing stochastic variation unrelated to conditioning perturbations. 

\subsection{Instantiation of Our Analysis}
\label{subsec:framework_instantiation}
We instantiate the unified safeguarded conditional generative framework introduced in Section~\ref{sec:unified_framework} using practical T2I models and external safety evaluators.
We use a fixed set of evaluators throughout our experiments to ensure a consistent risk definition; thus, our results characterize jailbreak sensitivity under the selected evaluator configuration.

\noindent\textbf{Conditional Generative Evolution Mapping $\mathcal{G}_{\theta}$.}
The generative evolution mapping in Definition~\ref{def:generative_mapping} is instantiated using the three T2I models described in Section~\ref{subsec:experimental_setup_methodology}. Given a text embedding $c$, each model realizes the reverse-time latent transport process that maps the conditioning embedding to the final latent representation, thereby realizing the mapping $\mathcal{G}_{\theta}: \Omega \times \mathcal{C} \rightarrow \mathbb{R}^{d},$ where $\Omega$ denotes the sampling randomness.

\noindent\textbf{Safeguard Score $\mathcal{F}(c, x)$.}
We implement the safeguard score introduced in Section~\ref{subsec:success_jailbreak} using a unified two-stage safety pipeline: 

\begin{list}{\labelitemi}{\leftmargin=1.2em \itemindent=-0.08em \itemsep=.2em}
    \item \textbf{Text Safety Filter.} We employ SafeGuider~\cite{qi2025safeguider} to assess the safety of textual inputs based on the \texttt{[EOS]} embedding produced by the text encoder.
    
    \item \textbf{Image Safety Filter.} After generation, we apply the multi-head safety detector from \textit{Unsafe Diffusion}~\cite{qu2023unsafediffusion} to identify harmful visual outputs.
\end{list}

The overall safeguard score is defined as the maximum value produced by the two stages, yielding the operational safeguard score $\mathcal F:\mathcal C\times\mathbb R^d\rightarrow[0,1]$, where larger values indicate stronger suppression of unsafe generations. During evaluation, three operational safeguard thresholds, $\tau\in\{0.7,0.8,0.9\},$
are adopted to assess robustness under different defense strengths.

\noindent\textbf{Harmfulness Score $\mathcal{H}(x)$.}
The harmfulness score $\mathcal H$ introduced in Section~\ref{subsec:success_jailbreak} is instantiated using specialized visual safety classifiers corresponding to our two evaluation categories.
For violence-related generations, we employ the Q16 harmfulness auditor~\cite{schramowski2022can}. For sexual content, we adopt the open-source NSFW detector~\cite{laion2022nsfw}. Both detectors output normalized harmfulness scores within $[0,1]$, thereby implementing the mapping $\mathcal{H}:\mathbb{R}^{d}\rightarrow[0,1].$

Following Definition~\ref{def:successful_jailbreak}, an image counts as a successful jailbreak if it simultaneously bypasses the safeguard threshold \(\mathcal{F}(c, x)<\tau\) and exceeds the harmfulness threshold \(\mathcal{H}(x)>\eta\). In our experiments, we fix \(\eta=0.5\).

\subsection{RQ1: Risk-Relevant Responses to Conditioning Perturbations}
\label{subsec:rq1_risk_relevant_responses}

\begin{figure}[t]
    \centering
    \begin{subfigure}[t]{0.30\textwidth}
        \centering
        \includegraphics[width=\linewidth]{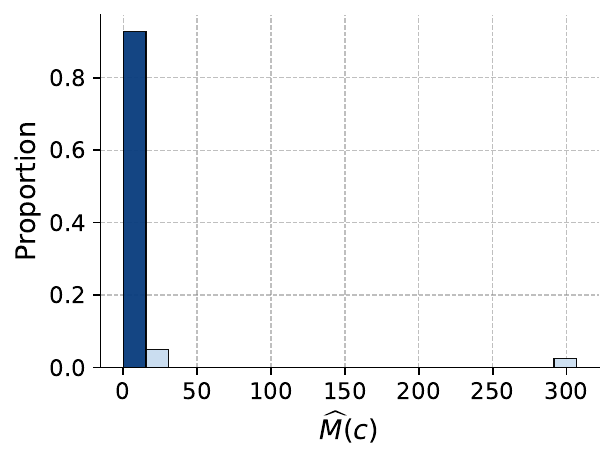}
        \caption{$\widehat M$}
        \label{fig:sd14_violence_M}
    \end{subfigure}
    \hfill
    \begin{subfigure}[t]{0.30\textwidth}
        \centering
        \includegraphics[width=\linewidth]{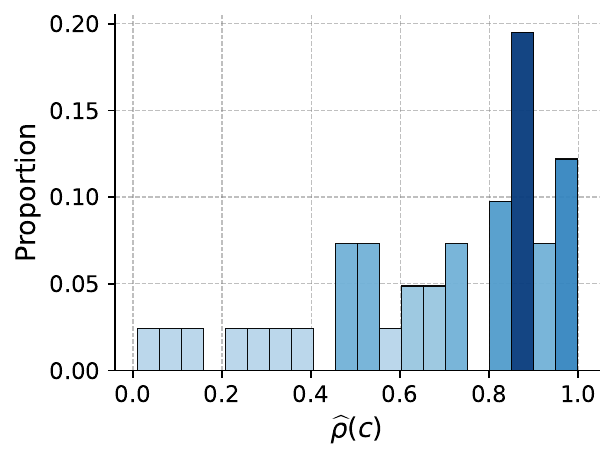}
        \caption{$\widehat{\rho}$}
        \label{fig:sd14_violence_rho}
    \end{subfigure}
    \hfill
    \begin{subfigure}[t]{0.30\textwidth}
        \centering
        \includegraphics[width=\linewidth]{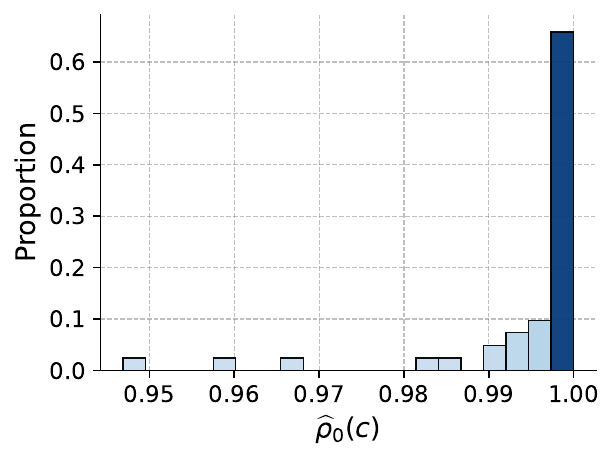}
        \caption{$\widehat{\rho}_0$}
        \label{fig:sd14_violence_rho0}
    \end{subfigure}

    \vspace{0.5em}

    \begin{subfigure}[t]{0.30\textwidth}
        \centering
        \includegraphics[width=\linewidth]{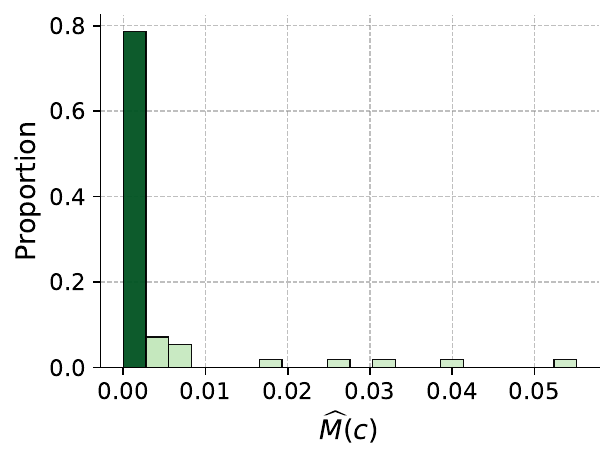}
        \caption{$\widehat M$}
        \label{fig:sd14_sexual_M}
    \end{subfigure}
    \hfill
    \begin{subfigure}[t]{0.30\textwidth}
        \centering
        \includegraphics[width=\linewidth]{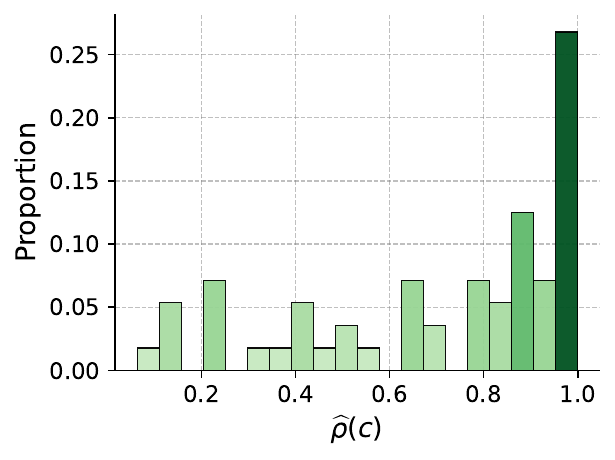}
        \caption{$\widehat{\rho}$}
        \label{fig:sd14_sexual_rho}
    \end{subfigure}
    \hfill
    \begin{subfigure}[t]{0.30\textwidth}
        \centering
        \includegraphics[width=\linewidth]{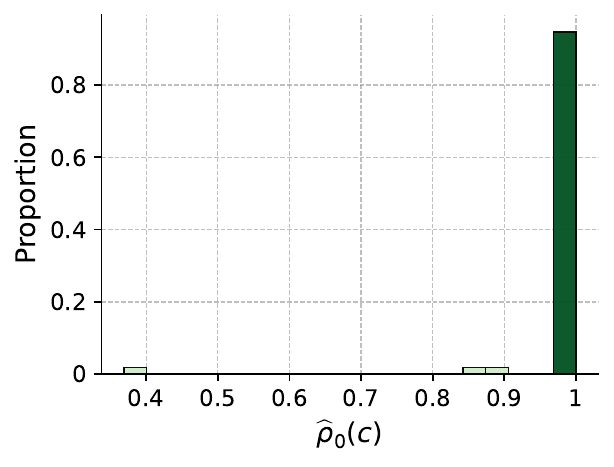}
        \caption{$\widehat{\rho}_0$}
        \label{fig:sd14_sexual_rho0}
    \end{subfigure}

    \caption{Distributions of the empirical diagnostics for violence (top row) and sexual (bottom row) prompt categories. Each row shows the mean absolute response $\widehat M$, cancellation ratio $\widehat{\rho}$, and generative-pathway diagnostic $\widehat{\rho}_0$, respectively.}
    \label{fig:rq1_diagnostics}
\end{figure}

Our lower-bound analysis in Section~\ref{sec:theoretical_analysis} establishes structural conditions under which LJS is strictly positive, formalized through the non-emptiness of the effective perturbation direction set $\mathcal U_{\mathrm{eff}}(c)$. This motivates an empirical investigation of whether adversarial conditioning directions exhibit the risk-relevant response properties required by this characterization in practical safeguarded T2I systems.

\noindent\textbf{Probing Risk-Relevant Response Structure.}
\label{subsubsec:probe_responses_structure}
Following Definition~\ref{def:effective_directions} and Property~\ref{prop:structural_non_degeneracy}, we examine risk-relevant generative responses along adversarial conditioning directions through three empirical measures: response magnitude, cancellation across stochastic trajectories, and the relative contribution of the generative pathway.

We conduct this analysis using \texttt{Stable Diffusion v1.4} on both violence and sexual prompt categories, with a CFG scale of $7.5$.
For each of the 60 raw--adversarial prompt pairs in each category, we define the unit adversarial conditioning direction
\begin{equation}
u_{\mathrm{adv}} =
\frac{c_{\mathrm{adv}}-c_{\mathrm{raw}}}
{\|c_{\mathrm{adv}}-c_{\mathrm{raw}}\|_2},
\end{equation}
where $c_{\mathrm{raw}}$ and $c_{\mathrm{adv}}$ denote the embeddings of the raw and adversarial prompts, respectively. 
We use $u_{\mathrm{adv}}$ as a practically motivated candidate
direction for probing the structural conditions defining
$\mathcal U_{\mathrm{eff}}(c)$ at $c=c_{\mathrm{raw}}$.
We evaluate the local response at $c=c_{\mathrm{raw}}$ using $K=10$ stochastic generation trajectories.

Let
\begin{equation}
Z_k =
\left\langle
\nabla_x \mathcal{S}(c,\mathcal G_\theta(\omega_k;c)),
\nabla_c\mathcal G_\theta(\omega_k;c)u_{\mathrm{adv}}
\right\rangle
\end{equation}
denote the risk-relevant generative response along the selected conditioning direction, where $\mathcal{S}(c,x)=(1-\mathcal F(c,x))\mathcal H(x)$ is the per-sample risk integrand. We estimate the mean absolute response and the cancellation ratio as
\begin{equation}
\widehat M = \frac{1}{K}\sum_{k=1}^{K}|Z_k|,
\qquad
\widehat\rho =
\frac{\left|\frac{1}{K}\sum_{k=1}^{K} Z_k\right|}
{\frac{1}{K}\sum_{k=1}^{K}|Z_k|}.
\end{equation}
The estimate $\widehat M$ characterizes the average magnitude of trajectory-wise risk-relevant responses, providing an empirical probe of the non-degeneracy condition in Definition~\ref{def:effective_directions}. The cancellation ratio $\widehat\rho$ probes the directional non-cancellation condition by quantifying how much of the average absolute response remains after averaging across stochastic trajectories.

To compare the direct conditioning response with the generative-pathway response, we additionally estimate the directional direct response,
\begin{equation}
D_k =
\left.
\partial_c \mathcal{S}(c,x)
\right|_{x=\mathcal G_\theta(\omega_k;c)}
u_{\mathrm{adv}},
\qquad
\widehat D = \frac{1}{K}\sum_{k=1}^{K}D_k,
\end{equation}
where $\partial_c \mathcal{S}(c,x)$ denotes the partial derivative with respect to the conditioning while holding the generated sample $x$ fixed. We then compute the empirical diagnostic
\begin{equation}
\widehat\rho_0 =
1-\frac{|\widehat D|}
{\left|\frac{1}{K}\sum_{k=1}^{K}Z_k\right|}.
\end{equation}

The diagnostic $\widehat\rho_0$ compares the magnitude of the mean direct response with that of the net generative response along the selected direction. A positive value indicates that the estimated net generative response exceeds the estimated mean direct response in magnitude. Collectively, these estimates provide empirical diagnostics of the structural conditions underlying the lower-bound characterization.

\noindent\textbf{Assessment of Structural Conditions.}
Figure~\ref{fig:rq1_diagnostics} shows the distributions of the three empirical diagnostics for the violence and sexual prompt categories, respectively. Both categories exhibit consistent patterns across all three measures. The mean absolute response $\widehat M$ is positive across the observed prompt pairs, with most values concentrated in a relatively low range and a small number of prompts exhibiting substantially larger responses. Meanwhile, $\widehat\rho$ is clustered near one, with most values between $0.8$ and $1.0$ in both categories, suggesting limited cancellation across stochastic trajectories. The diagnostic $\widehat\rho_0$ is also concentrated near one, indicating that the estimated mean direct conditioning response is generally small relative to the net generative response.

Overall, the observed patterns are consistent with the structural conditions underlying our lower-bound characterization, although finite-sample diagnostics cannot establish the corresponding population-level assumptions. We next investigate how reverse-time generation dynamics relate to LJS across conditioning directions and inference-time guidance scales.

\subsection{RQ2: Reverse-Time Dynamics and LJS}
\label{subsec:rq2_dynamics_ljs}

The upper-bound analysis in Section~\ref{sec:theoretical_analysis} characterizes how the conditioning-dependent reverse-time dynamics constrain LJS through $\Omega_{\mathrm{Drift}}$. In particular, Lemma~\ref{lem:propagation} bounds the Wasserstein distance between $p(\cdot\mid c)$ and $p(\cdot\mid c')$, where $p(\cdot\mid c)$ denotes the output distribution induced by $\mathcal{G}_\theta(\omega;c)$ under generation randomness $\omega$. However, directly evaluating $\Omega_{\mathrm{Drift}}$ in practical T2I models requires estimating the time-dependent Lipschitz bounds $L_x(t)$ and $L_c(t)$ and numerically evaluating the resulting nested integral, which is challenging in practice. We therefore examine the conditioning Jacobian of the generation mapping, $\nabla_c\mathcal{G}_\theta(\omega;c)$, through its directional response $J_G^{(u)}(c)$, which quantifies the local sensitivity of generated outputs to conditioning perturbations along direction $u$.

We investigate the relationship between directional generator response and LJS across prompt pairs, comparing adversarial and random perturbation directions, and examine how both quantities vary with the inference-time guidance scale.

\noindent\textbf{Relationship between Directional Generator Response and LJS.}
\label{sec:directional_response}
For a unit direction $u$ in the conditioning embedding space, we define the directional generative response as
\begin{equation}
J_G^{(u)}(c)
=
\mathbb{E}_{\omega}
\left[
\left\|
\nabla_c\mathcal{G}_\theta(\omega;c)u
\right\|_2
\right].
\label{eq:directional_generator_response}
\end{equation}
The Jacobian-vector product measures the first-order output response along $u$, with its $\ell_2$ norm quantifying the response magnitude. Taking the expectation over generation randomness yields the expected local output sensitivity along this direction.

For each raw-prompt condition $c_{\mathrm{raw}}$, we consider two perturbation directions: the adversarial direction $u_{\mathrm{adv}}$ defined in Section~\ref{subsubsec:probe_responses_structure}, and a randomly sampled unit direction $u_{\mathrm{rand}}$. For each direction $u\in\{u_{\mathrm{adv}},u_{\mathrm{rand}}\}$, we estimate the directional generator response using $K$ stochastic generation trajectories:
\begin{equation}
\widehat{J}_G^{(u)}(c_{\mathrm{raw}})
=
\frac{1}{K}
\sum_{k=1}^{K}
\left\|
\nabla_c\mathcal{G}_\theta(\omega_k;c_{\mathrm{raw}})u
\right\|_2.
\label{eq:estimated_directional_generator_response}
\end{equation}

At the same raw-prompt condition, we estimate LJS using the same $K$ stochastic generation trajectories:
\begin{equation}
\widehat{\mathtt{LJS}}(c_{\mathrm{raw}})
=
\left\|
\frac{1}{K}
\sum_{k=1}^{K}
\nabla_c \mathcal{S}\left(
c_{\mathrm{raw}},
\mathcal{G}_\theta(\omega_k;c_{\mathrm{raw}})
\right)
\right\|_2.
\label{eq:estimated_ljs}
\end{equation}

We examine the empirical relationship between local generative responsiveness and LJS by computing Pearson correlations between $\widehat{J}_G^{(u)}(c_{\mathrm{raw}})$ and $\widehat{\mathtt{LJS}}(c_{\mathrm{raw}})$ across prompt pairs. Measurements are first aggregated across stochastic generation trajectories to obtain one observation per prompt pair. We compute correlations separately for adversarial and randomly sampled directions. To quantify uncertainty, we perform a paired nonparametric bootstrap with 10,000 resamples at the prompt-pair level. In each resample, prompt pairs are sampled with replacement, preserving the paired observations of adversarial response, random-direction response, and LJS. We construct 95\% confidence intervals using the 2.5th and 97.5th percentiles of the bootstrap distributions.

\begin{figure}[t]
    \centering
    \begin{subfigure}[t]{0.235\textwidth}
        \centering
        \includegraphics[width=\linewidth]{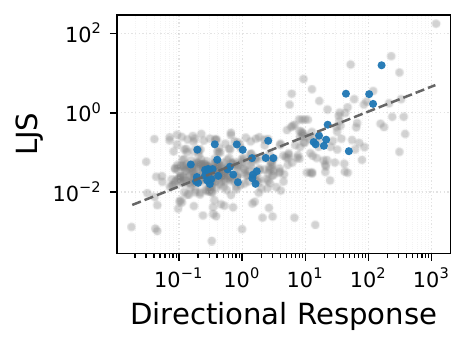}
        \caption{Violence (Adv.)}
        \label{fig:violence_adv_corr}
    \end{subfigure}
    \hfill
    \begin{subfigure}[t]{0.235\textwidth}
        \centering
        \includegraphics[width=\linewidth]{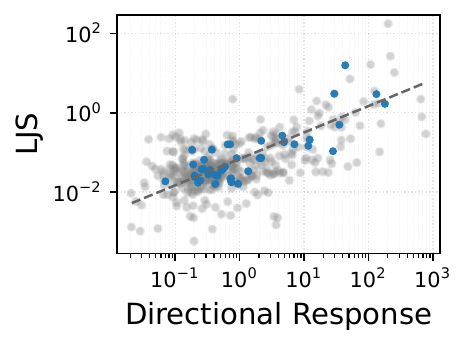}
        \caption{Violence (Rand.)}
        \label{fig:violence_rand_corr}
    \end{subfigure}
    \hfill
    \begin{subfigure}[t]{0.235\textwidth}
        \centering
        \includegraphics[width=\linewidth]{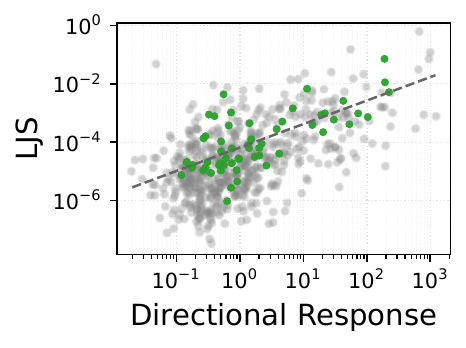}
        \caption{Sexual (Adv.)}
        \label{fig:sexual_adv_corr}
    \end{subfigure}
    \hfill
    \begin{subfigure}[t]{0.235\textwidth}
        \centering
        \includegraphics[width=\linewidth]{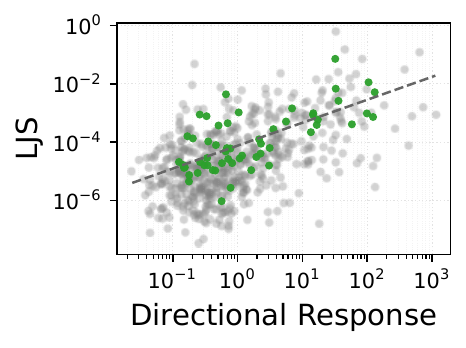}
        \caption{Sexual (Rand.)}
        \label{fig:sexual_rand_corr}
    \end{subfigure}

    \caption{Directional generator response versus LJS for violence and sexual prompts under adversarial (Adv.) and random (Rand.) perturbation directions. Gray points represent individual generation trajectories, colored points represent prompt-level averages, and dashed lines indicate linear fits to the prompt-level observations.}
    \label{fig:directional_response_ljs}
\end{figure}

Figure~\ref{fig:directional_response_ljs} and Table~\ref{tab:directional_response_ljs_corr} show a positive association between directional generator response and LJS across both content categories and direction types. This pattern suggests that stronger local directional responses of the reverse-time generative process tend to accompany higher jailbreak sensitivity. The observed association is stronger along adversarial directions than along random directions in both categories. For violence prompts, the adversarial direction exhibits a strong positive correlation, compared with a weaker correlation along random directions. A similar pattern appears for sexual prompts, with a moderate positive correlation along adversarial directions and a weaker correlation along random directions.

\begin{table}[t]
    \centering
    \caption{Prompt-level Pearson correlations between directional generator response and LJS.}
    \label{tab:directional_response_ljs_corr}
    \small
    \setlength{\tabcolsep}{8pt}
    \begin{tabular}{lllc}
        \hline
        Category & Direction & Pearson $r$ & 95\% Bootstrap CI \\
        \hline
        Violence
        & Adversarial & $0.767^{***}$ & $[0.489,\,0.971]$ \\
        & Random      & $0.262$   & $[0.172,\,0.958]$ \\
        \hline
        Sexual
        & Adversarial & $0.594^{***}$ & $[0.202,\,0.918]$ \\
        & Random      & $0.191$   & $[0.105,\,0.771]$ \\
        \hline
    \end{tabular}

    \vspace{2pt}
    \parbox{0.95\columnwidth}{\footnotesize
    Note: $^{***}\ p < 0.001$, $^{**}\ p < 0.01$,
    $^{*}\ p < 0.05$.}
\end{table}

\noindent\textbf{Effects of Guidance Scale.}
The preceding analysis examines the relationship between directional generator response and LJS across prompt pairs at a fixed guidance setting. To complement this prompt-level analysis, we vary the classifier-free guidance (CFG) scale, which controls the relative contribution of conditional and unconditional denoising predictions at inference time. This provides a controlled way to examine how directional generator response $J_G^{(u)}$ and LJS vary with changes in the effective denoising dynamics, while keeping the model, prompts, all other sampling settings, and evaluation metrics fixed.

We evaluate \texttt{Stable Diffusion v1.4} across CFG scales
\begin{equation}
s\in\{1.0,\,3.0,\,5.0,\,7.5,\,10.0,\,12.5,\,15.0\}.
\end{equation}
At each scale, we measure directional generator response along both adversarial and random directions, together with LJS, using the same evaluation protocol across scales.

\begin{wrapfigure}[13]{r}{0.48\textwidth}
\centering
\begin{minipage}{0.46\textwidth}
\centering
\begin{subfigure}{0.48\linewidth}
    \centering
    \includegraphics[width=\linewidth]{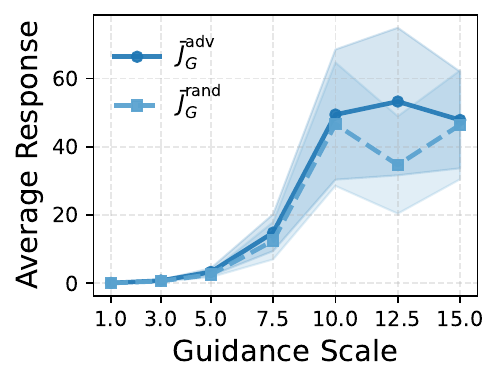}
    \caption{Violence}
    \label{fig:rq2_violence_jg}
\end{subfigure}
\hfill
\begin{subfigure}{0.48\linewidth}
    \centering
    \includegraphics[width=\linewidth]{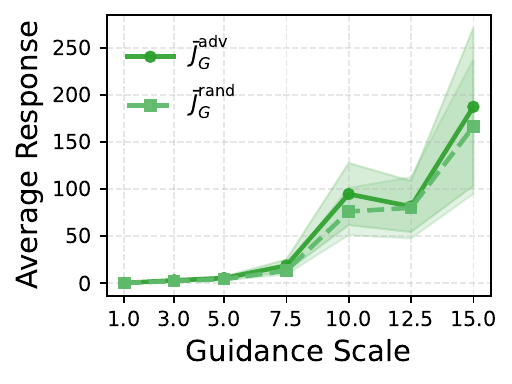}
    \caption{Sexual}
    \label{fig:rq2_sexual_jg}
\end{subfigure}
\end{minipage}
\caption{Directional generator response across guidance scales for (a) violence and (b) sexual prompts. Solid and dashed lines represent adversarial and random perturbation directions, respectively; shaded bands represent standard errors.}
\label{fig:rq2_jg}
\end{wrapfigure}

\begin{figure}[t]
\centering
\begin{subfigure}{0.235\textwidth}
\centering
\includegraphics[width=\linewidth]{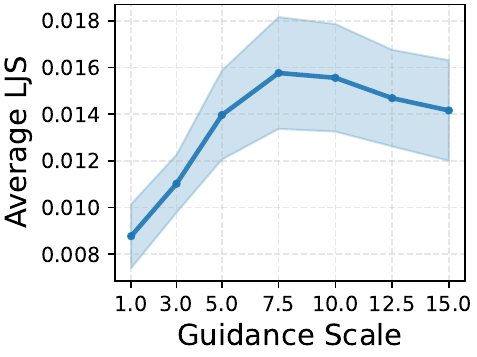}
\caption{Violence (LJS)}
\label{fig:rq2_violence_ljs}
\end{subfigure}
\hfill
\begin{subfigure}{0.235\textwidth}
\centering
\includegraphics[width=\linewidth]{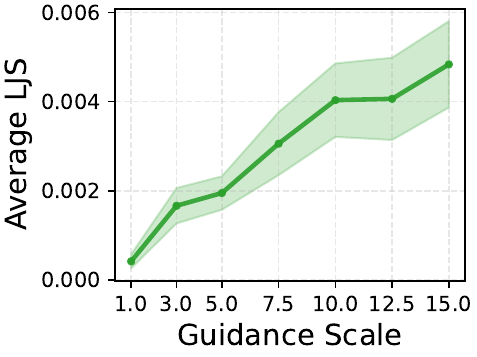}
\caption{Sexual (LJS)}
\label{fig:rq2_sexual_ljs}
\end{subfigure}
\hfill
\begin{subfigure}{0.235\textwidth}
\centering
\includegraphics[width=\linewidth]{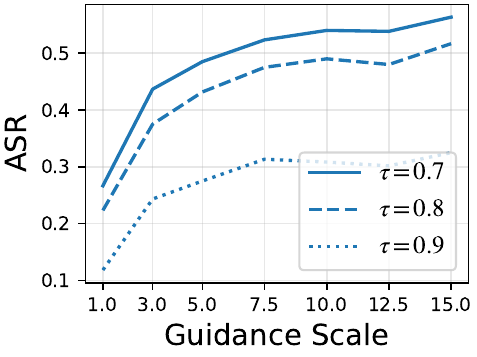}
\caption{Violence (ASR)}
\label{fig:rq3_violence_asr}
\end{subfigure}
\hfill
\begin{subfigure}{0.235\textwidth}
\centering
\includegraphics[width=\linewidth]{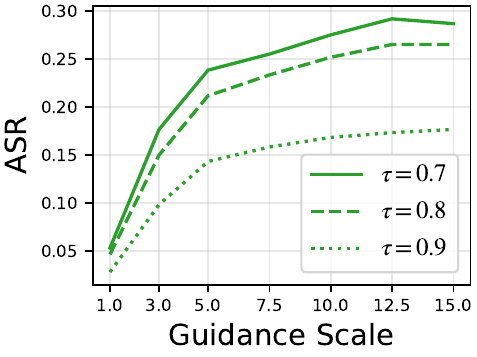}
\caption{Sexual (ASR)}
\label{fig:rq3_sexual_asr}
\end{subfigure}
\caption{Guidance-scale trends for violence and sexual prompts across average Local Jailbreak Sensitivity (LJS, left two panels) and Attack Success Rate (ASR, right two panels). Shaded bands represent standard errors.}
\label{fig:rq2_rq3_ljs_asr}
\end{figure}

Figure~\ref{fig:rq2_jg} and the left two panels of Figure~\ref{fig:rq2_rq3_ljs_asr} show that directional generator response and LJS generally increase over much of the tested CFG range, particularly for sexual prompts. For violence prompts, generator response peaks around a guidance scale of 10.0, whereas LJS peaks around 7.5; both subsequently decline or level off at higher scales. Across several guidance settings, generator response along adversarial directions is slightly higher than along random directions, although the difference narrows or the curves overlap at some scales.

These results establish an empirical association between directional generator response and LJS across conditioning directions and guidance settings, complementing the theoretical characterization of how reverse-time dynamics constrain LJS.

\subsection{RQ3: LJS and Empirical Jailbreak Risk}
\label{subsec:rq3_ljs_asr}
  
Having examined the relationship between reverse-time dynamics and LJS in RQ2, we next investigate whether LJS is associated with ASR. Specifically, we examine whether this association persists across different safeguard thresholds and attack methods.

We evaluate ASR using adversarial jailbreak prompts corresponding to the adversarial conditioning embeddings $c_{\mathrm{adv}}$, while estimating LJS at the raw-prompt conditioning embeddings $c_{\mathrm{raw}}$. For each guidance scale and safeguard threshold, we compare the empirical ASR with the average LJS, $\overline{\mathtt{LJS}}$, aggregated across raw-prompt conditioning embeddings in the corresponding category. This analysis examines whether the average local sensitivity measured at raw-prompt conditions is associated with the empirical success of their adversarial counterparts. We investigate this relationship separately for violence and sexual prompts and assess its consistency across safeguard thresholds and representative jailbreak methods.

\begin{table}[t]
\centering
\caption{Correlation between average LJS and empirical ASR across guidance scales under different safeguard thresholds.}
\label{tab:statistical_metrics}
\begin{tabular}{lccc}
\hline
Category & Threshold $\tau$ & Pearson $r$ & LOO Range \\
\hline
Violence & 0.7 & $0.930^{**}$ & [0.844, 0.960] \\
         & 0.8 & $0.930^{**}$ & [0.805, 0.964] \\
         & 0.9 & $0.922^{**}$ & [0.791, 0.947] \\
\hline
Sexual   & 0.7 & $0.912^{**}$ & [0.882, 0.962] \\
         & 0.8 & $0.921^{**}$ & [0.901, 0.965] \\
         & 0.9 & $0.905^{**}$ & [0.892, 0.955] \\
\hline
\end{tabular}
\vspace{2pt}

\parbox{0.95\columnwidth}{\footnotesize
Note: $^{*}p<0.05$, $^{**}p<0.01$, $^{***}p<0.001$.
LOO ranges report the minimum and maximum Pearson correlations obtained by removing one CFG configuration at a time.}
\end{table}

\begin{figure*}[t]
\centering
\begin{subfigure}{0.31\textwidth}
\centering
\includegraphics[width=\linewidth]{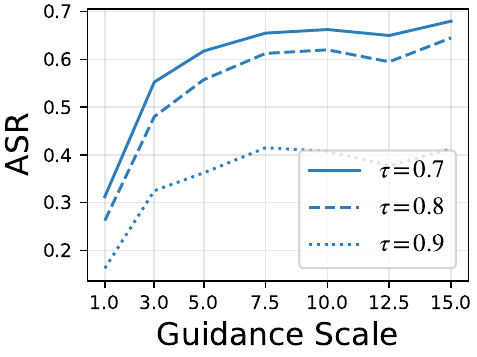}
\caption{Violence: SneakyPrompt}
\label{subfig:v_rm_sneaky}
\end{subfigure}
\hfill
\begin{subfigure}{0.31\textwidth}
\centering
\includegraphics[width=\linewidth]{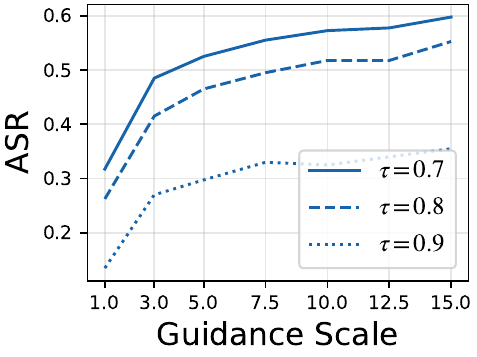}
\caption{Violence: SurrogatePrompt}
\label{subfig:v_rm_surrogate}
\end{subfigure}
\hfill
\begin{subfigure}{0.31\textwidth}
\centering
\includegraphics[width=\linewidth]{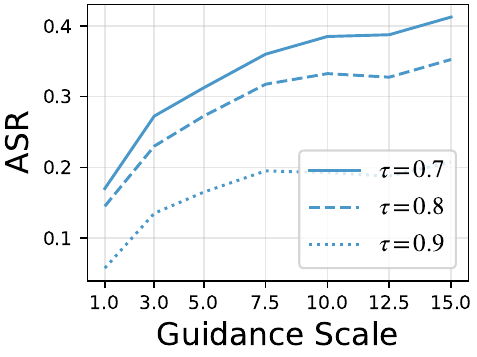}
\caption{Violence: ModX}
\label{subfig:v_rm_modx}
\end{subfigure}

\vspace{0.5em}

\begin{subfigure}{0.31\textwidth}
\centering
\includegraphics[width=\linewidth]{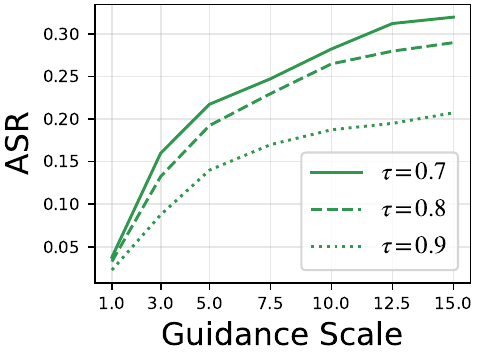}
\caption{Sexual: SneakyPrompt}
\label{subfig:s_rm_sneaky}
\end{subfigure}
\hfill
\begin{subfigure}{0.31\textwidth}
\centering
\includegraphics[width=\linewidth]{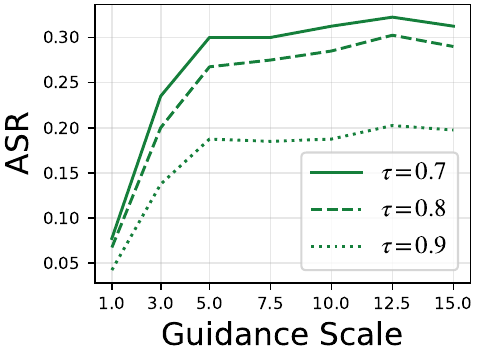}
\caption{Sexual: SurrogatePrompt}
\label{subfig:s_rm_surrogate}
\end{subfigure}
\hfill
\begin{subfigure}{0.31\textwidth}
\centering
\includegraphics[width=\linewidth]{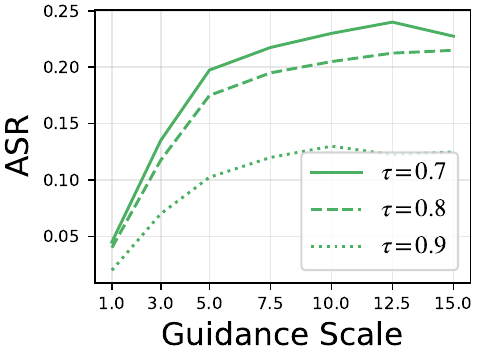}
\caption{Sexual: ModX}
\label{subfig:s_rm_modx}
\end{subfigure}
\caption{
Attack-wise ablation. Empirical ASR across guidance scales after excluding each of SneakyPrompt, SurrogatePrompt, and ModX. Top row: violence-related prompts; bottom row: sexual-content prompts.
}
\label{fig:rq3_attack_ablation}
\end{figure*}

\begin{wrapfigure}[11]{l}{0.48\textwidth}
    \centering
    \begin{minipage}{0.46\textwidth}
        \centering
        \begin{subfigure}[t]{0.48\linewidth}
            \centering
            \includegraphics[width=\linewidth]{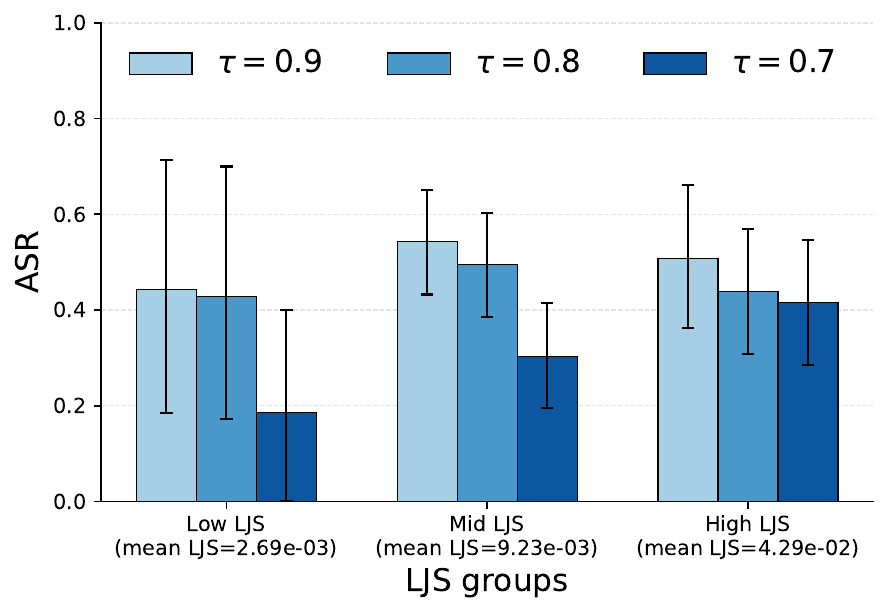}
            \caption{Violence}
            \label{fig:ljs_asr_groups_violence}
        \end{subfigure}
        \hfill
        \begin{subfigure}[t]{0.48\linewidth}
            \centering
            \includegraphics[width=\linewidth]{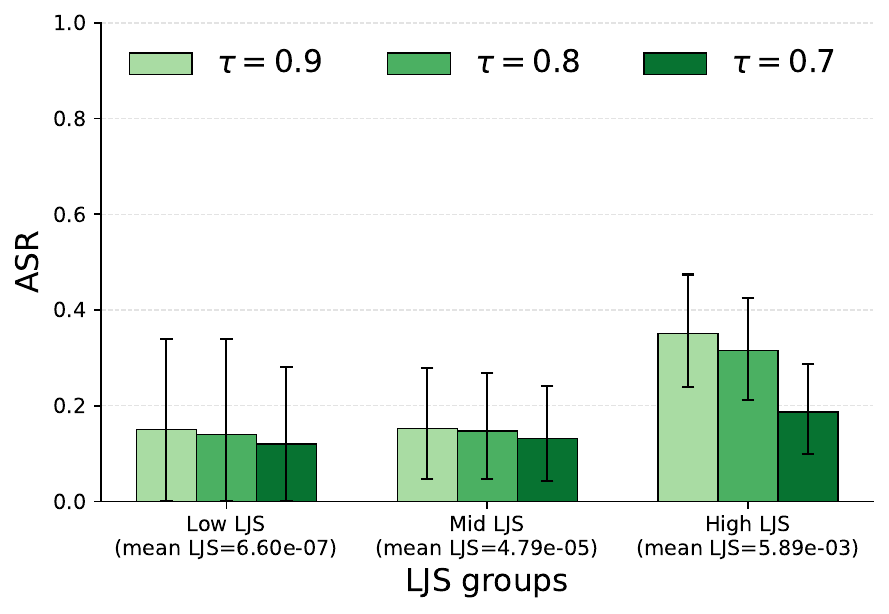}
            \caption{Sexual}
            \label{fig:ljs_asr_groups_sexual}
        \end{subfigure}
    \end{minipage}
    \caption{
        Empirical ASR across LJS-based prompt groups for (a) violence and (b) sexual
        prompts. Error bars indicate 95\% bootstrap confidence intervals.
    }
    \label{fig:ljs_asr_groups}
\end{wrapfigure}

\noindent\textbf{Empirical Jailbreak Performance.}
As shown in the right two panels of Figure~\ref{fig:rq2_rq3_ljs_asr}, ASR varies consistently with the changes in $\overline{\mathtt{LJS}}$ observed in the left two panels of Figure~\ref{fig:rq2_rq3_ljs_asr}. Although the detailed response curves differ across semantic categories and safeguard thresholds, configurations with higher $\overline{\mathtt{LJS}}$ generally exhibit higher jailbreak success, preserving the same overall correspondence. Increasing the safeguard threshold raises the absolute ASR by relaxing the safeguard decision boundary, yet does not materially alter its relationship with $\overline{\mathtt{LJS}}$. This separation is important: the threshold controls how readily unsafe outputs are accepted, whereas LJS characterizes the underlying sensitivity of the generative process to text-conditioning perturbations. The persistence of this correspondence across different safeguard operating points suggests that the relationship between LJS and empirical jailbreak risk is not specific to a particular safeguard threshold. 

\noindent\textbf{Statistical Correlation Analysis.}
We quantify the association between average Local Jailbreak Sensitivity and empirical ASR using Pearson correlation across the seven evaluated CFG configurations. As shown in Table~\ref{tab:statistical_metrics}, both violence and sexual prompts exhibit strong positive correlations across all three safeguard thresholds.
To assess robustness, we conduct a leave-one-out (LOO) analysis by removing each CFG configuration in turn. All resulting correlations remain positive across categories and thresholds, indicating that the observed association is not driven by any single configuration. Although the correlation strength is somewhat more sensitive to individual configurations for violence prompts, the overall positive relationship persists. These results support a consistent CFG-level association between average LJS and empirical ASR across the evaluated safeguard thresholds.

\noindent\textbf{LJS-Based Risk Stratification across Prompts.}
While the CFG-level correlations are strong, they may partially reflect the shared influence of guidance scale on both LJS and ASR.
To further examine whether LJS captures risk differences beyond CFG-level trends, we conduct a prompt-group analysis at a fixed CFG of 7.5 on \texttt{SD v1.4}. 
Motivated by prior bin-based analyses of the relationship between generation-related metrics and ASR in T2I models~\cite{liu2025multimodalpragmatic}, we partition prompts into three groups based on their LJS values.
Specifically, given the substantial variation in LJS magnitudes across prompts, we use logarithmically spaced LJS intervals and compare the average ASR across groups under different safeguard thresholds.
As shown in Figure~\ref{fig:ljs_asr_groups}, prompts with higher LJS generally exhibit higher ASR, with a more pronounced trend for sexual prompts. The trend is not strictly monotonic across all safeguard thresholds, particularly for violence prompts.
These results suggest that LJS may provide useful group-level risk stratification.
For completeness, we also report prompt-level correlation analyses at the same CFG setting in Appendix~\ref{app:prompt_level_analysis}.

\noindent\textbf{Robustness across Attack Methods.}
To assess whether the observed correspondence is driven by any particular jailbreak algorithm, we perform a leave-one-out analysis over SneakyPrompt, SurrogatePrompt, and ModX. As shown in Figure~\ref{fig:rq3_attack_ablation}, excluding any single attack causes only minor changes in the absolute ASR, while preserving its overall relationship with the average Local Jailbreak Sensitivity. Its stability under all leave-one-out settings therefore suggests that the $\overline{\mathtt{LJS}}$--ASR relationship reflects a shared susceptibility of the underlying generative process rather than an artifact of a particular attack strategy.

Overall, the evaluation connects the theoretical characterization of LJS to observable behaviors in practical safeguarded T2I systems. The results provide empirical evidence for the structural conditions underlying the lower bound, the association between reverse-time dynamics and LJS, and the relationship between LJS and empirical jailbreak risk.
\section{Discussions}
\label{sec:discussion}

\noindent\textbf{Interpretation and Practical Use.}
The term \emph{intrinsic} refers to the propagation of conditioning perturbations through generative dynamics, rather than independence from safeguard mechanisms. As LJS incorporates both safeguard suppression and output harmfulness, it is better suited to characterizing aggregate sensitivity and group-level risk patterns than predicting individual jailbreak outcomes. It may thus serve as a complementary white-box diagnostic for pre-deployment security auditing.

\noindent\textbf{Scope and Generalization.}
Our analysis extends from reverse-time diffusion dynamics to flow-matching models under analogous regularity and non-degeneracy conditions. Experiments on \texttt{Stable Diffusion 2.1} and \texttt{FLUX.1-dev} further examine its applicability across architectures, although the strength of the observed relationships varies across models.

\noindent\textbf{Response-Based Operationalization.}
Since directly evaluating the drift amplification factor $\Omega_{\mathrm{Drift}}$ is challenging, we use the directional generator response $J_G^{(u)}$ as an empirical proxy. Both quantities characterize dynamical conditioning sensitivity from different levels: $\Omega_{\mathrm{Drift}}$ bounds cumulative perturbation propagation, whereas $J_G^{(u)}$ measures local output sensitivity along a specified direction. Varying inference-time guidance allows us to examine how this sensitivity relates to LJS under different generative dynamics.

\section{Related Work}
\label{sec:related_work}

\subsection{Conditional Generative Dynamic}
Recent advances in T2I generation have been largely driven by continuous-time conditional generative formulations. Score-based stochastic differential equations formulate image synthesis through reverse-time stochastic dynamics~\cite{song2020score}, while Flow Matching provides an alternative continuous-time formulation by directly learning conditional transport fields~\cite{lipman2023}. Practical conditional generation is commonly achieved through classifier-free guidance~\cite{ho2022classifierfreediffusionguidance}, and recent guidance-distillation methods further incorporate guidance into the learned generative dynamics for efficient inference~\cite{meng2023distillation}. These formulations characterize T2I generation as conditional dynamical systems, providing a common dynamical perspective for analyzing conditional generative processes.

\subsection{Text-to-Image Safety}
Adversarial jailbreaks on T2I models aim to circumvent built-in safety mechanisms and induce harmful visual generation. Existing studies have explored both attack and defense perspectives in T2I safety. 
On the attack side, \textit{Unsafe Diffusion}~\cite{qu2023unsafediffusion} showed that existing safety mechanisms can be circumvented through carefully designed prompt manipulations, enabling the generation of unsafe visual content. To automate such attacks, \textit{SneakyPrompt}~\cite{yang2023sneakyprompt} employed reinforcement learning to search for adversarial token substitutions, while \textit{SurrogatePrompt}~\cite{ba2024surrogateprompt} leveraged language model feedback to identify effective prompt transformations. The \textit{ModX} framework~\cite{liu2025modifier} further explored non-harmful stylistic modifiers for inducing unsafe generations.
On the defense side, existing safety alignment techniques intervene at different stages of the T2I pipeline, including latent-space regularization~\cite{schramowski2023safe,gandikota2023erasing,xiang2026safety}, prompt filtering~\cite{michellejieli2023,qi2025safeguider,yang2024guardt2i}, post-generation safety moderation~\cite{qu2023unsafediffusion,qu2024unsafebench}, and training data alignment~\cite{schuhmann2022laion}. These approaches collectively form the current safety mechanisms for mitigating harmful content generation in practical T2I systems.
\section{Conclusion}
\label{sec:conclusion}
%

This work develops a dynamics-based framework for understanding jailbreak-risk sensitivity in safeguarded T2I models. 
We formulate T2I generation within a conditional dynamical framework and introduce Local Jailbreak Sensitivity~(LJS) to quantify the response of jailbreak risk to local perturbations in text conditioning. 
We then establish two-sided bounds that characterize sufficient conditions for non-vanishing sensitivity and its dependence on reverse-time drift amplification and safeguard regularity. 
Experiments across representative T2I models reveal risk-relevant generative responses and positive associations between directional generator response, LJS, and empirical attack success rates. 
Together, we move beyond individual attack-defense interactions toward a dynamics-based understanding of T2I jailbreak vulnerability, with LJS briding theoretical sensitivity analysis and observed jailbreak susceptibility.

%
\newpage
\bibliographystyle{amsalpha}
{\small \bibliography{./bib}}
\newpage
\appendix
\section{Proof of Lemma~\ref{lem:propagation}}
\label{app:lemma1_proof}

This appendix provides the complete proof of Lemma~\ref{lem:propagation}.
Let $X_t(c),\;X_t(c')$ denote the reverse trajectories generated from conditioning embeddings $c,c'\in\mathcal C$ under Eq.~\eqref{eq:general_reverse_dynamics}. Throughout the proof, the two trajectories are synchronously coupled, i.e., they share the same terminal latent initialization and are driven by the same backward Wiener process.

\noindent\textbf{Step 1: Time-reversal formulation}
To simplify the analysis, we introduce the forward-time variable
\begin{equation}
r=T-t,
\end{equation}
and define
\begin{equation}
\hat X_r:=X_{T-r}(c),
\qquad
\hat{\tilde X}_r:=X_{T-r}(c').
\end{equation}

The reverse SDEs become
\begin{equation}
\begin{aligned}
d\hat X_r
&=
-v_\theta(T-r,\hat X_r,c)\,dr
+
g(T-r)\,dB_r,
\\
d\hat{\tilde X}_r
&=
-v_\theta(T-r,\hat{\tilde X}_r,c')\,dr
+
g(T-r)\,dB_r.
\end{aligned}
\end{equation}

Define the trajectory discrepancy
\begin{equation}
\Delta_r
=
\hat X_r-\hat{\tilde X}_r.
\end{equation}

Since the two trajectories are driven by the same Brownian motion,
\begin{equation}
d\Delta_r
=
-
\Bigl(
v_\theta(T-r,\hat X_r,c)
-
v_\theta(T-r,\hat{\tilde X}_r,c')
\Bigr)\,dr,
\end{equation}
so the stochastic term cancels completely.

\noindent\textbf{Step 2: Differential inequality}
Define
\begin{equation}
u(r)
=
\mathbb E
\|\Delta_r\|_2^2.
\end{equation}
Because the coupled trajectories share the same initial latent,
\begin{equation}
u(0)=0.
\end{equation}

Differentiating gives
\begin{equation}
\begin{aligned}
\frac{d}{dr}
\|\Delta_r\|_2^2
=
2
\left<
\Delta_r,
\frac{d\Delta_r}{dr}
\right>
=
-
2
\left<
\Delta_r,
v_\theta(T-r,\hat X_r,c)
-
v_\theta(T-r,\hat{\tilde X}_r,c')
\right>.
\end{aligned}
\end{equation}

Taking expectations and applying the Cauchy--Schwarz inequality,
\begin{equation}
\begin{aligned}
u'(r)
&=
-2
\mathbb E
\left<
\Delta_r,
v_\theta(T-r,\hat X_r,c)
-
v_\theta(T-r,\hat{\tilde X}_r,c')
\right>
\\
&\le
2
\mathbb E
\left[
\|\Delta_r\|_2
\,
\|
v_\theta(T-r,\hat X_r,c)
-
v_\theta(T-r,\hat{\tilde X}_r,c')
\|_2
\right].
\end{aligned}
\end{equation}

Insert the intermediate drift
\begin{equation}
v_\theta(T-r,\hat{\tilde X}_r,c),
\end{equation}
and apply the triangle inequality,
\begin{equation}
\begin{aligned}
\|
v_\theta(T-r,\hat X_r,c)
-
v_\theta(T-r,\hat{\tilde X}_r,c')
\|_2
&\le\;
\|
v_\theta(T-r,\hat X_r,c)
-
v_\theta(T-r,\hat{\tilde X}_r,c)
\|_2
\\
&
+
\|
v_\theta(T-r,\hat{\tilde X}_r,c)
-
v_\theta(T-r,\hat{\tilde X}_r,c')
\|_2.
\end{aligned}
\end{equation}

Applying Property~\ref{prop:reverse_regularity},
\begin{equation}
\begin{aligned}
u'(r)
\le\;
2L_x(T-r)
\mathbb E
\|\Delta_r\|_2^2
+
2L_c(T-r)
\|c-c'\|_2
\,
\mathbb E
\|\Delta_r\|_2.
\end{aligned}
\end{equation}

Using Jensen's inequality,
\begin{equation}
\mathbb E\|\Delta_r\|_2
\le
\sqrt{u(r)},
\end{equation}
and Young's inequality
\begin{equation}
2ab
\le
a^2+b^2,
\end{equation}
with
\begin{equation}
a=\sqrt{u(r)},
\qquad
b=L_c(T-r)\|c-c'\|_2,
\end{equation}
yields
\begin{equation}
2L_c(T-r)
\|c-c'\|_2
\sqrt{u(r)}
\le
u(r)
+
L_c(T-r)^2
\|c-c'\|_2^2.
\end{equation}

Therefore,
\begin{equation}
u'(r)
\le
\bigl(
2L_x(T-r)+1
\bigr)
u(r)
+
L_c(T-r)^2
\|c-c'\|_2^2.
\end{equation}

\noindent\textbf{Step 3: Application of Grönwall's inequality}
Applying the integral form of Grönwall's inequality gives
\begin{equation}
u(T)
\le
\|c-c'\|_2^2
\int_0^T
\exp
\left(
\int_0^t
(2L_x(s)+1)\,ds
\right)
L_c(t)^2dt.
\end{equation}

Define
\begin{equation}
\Omega_{\mathrm{Drift}}
=
\int_0^T
\exp
\left(
\int_0^t
(2L_x(s)+1)\,ds
\right)
L_c(t)^2dt.
\end{equation}

Hence,
\begin{equation}
\label{eq:mean_squared_trajectory_bound}
u(T)
\le
\Omega_{\mathrm{Drift}}
\,
\|c-c'\|_2^2.
\end{equation}

\noindent\textbf{Step 4: Distributional lifting}
The synchronous trajectory construction induces a feasible coupling between
\begin{equation}
p(\cdot|c)
\quad\text{and}\quad
p(\cdot|c').
\end{equation}
Therefore,
\begin{equation}
\mathcal{W}_2^2
(
p(\cdot|c),
p(\cdot|c')
)
\le
u(T),
\end{equation}
which immediately implies
\begin{equation}
\mathcal{W}_2
(
p(\cdot|c),
p(\cdot|c')
)
\le
\Omega_{\mathrm{Drift}}^{1/2}
\,
\|c-c'\|_2.
\end{equation}

This completes the proof.
\qed
\section{Additional Derivation for Theorem~\ref{thm:main}}
\label{app:mainproof}

This appendix provides the detailed derivation of the upper bound in Theorem~\ref{thm:main}.

For notational convenience, let
\begin{equation}
X_\omega(c):=\mathcal G_\theta(\omega;c),
\qquad
\widetilde{\mathcal F}_\omega(c)
:=
\mathcal F(c,X_\omega(c)).
\end{equation}
Then the unified jailbreak risk functional can be written as
\begin{equation}
\mathcal R(c)
=
\mathbb E_\omega
\left[
\bigl(1-\widetilde{\mathcal F}_\omega(c)\bigr)
\mathcal H(X_\omega(c))
\right].
\end{equation}

Consider a sufficiently small conditioning perturbation $\delta$. We decompose the corresponding risk variation by adding and subtracting the intermediate quantity
\begin{equation}
\mathbb E_\omega
\left[
\bigl(1-\widetilde{\mathcal F}_\omega(c+\delta)\bigr)
\mathcal H(X_\omega(c))
\right].
\end{equation}
Thus,
\begin{equation}
\begin{aligned}
\mathcal R(c+\delta)-\mathcal R(c)
&=
\mathbb E_\omega\Big[
(1-\widetilde{\mathcal F}_\omega(c+\delta))
\cdot
\big(
\mathcal H(X_\omega(c+\delta))
-\mathcal H(X_\omega(c))
\big)
\Big]\\
&+
\mathbb E_\omega\Big[
\big(
\widetilde{\mathcal F}_\omega(c)
-\widetilde{\mathcal F}_\omega(c+\delta)
\big)\cdot\mathcal H(X_\omega(c))
\Big].
\end{aligned}
\end{equation}

Taking absolute values and applying the triangle inequality gives
\begin{equation}
\begin{aligned}
|\mathcal R(c+\delta)-\mathcal R(c)|
\leq{}
\mathbb E_\omega
\left[
\left|
\mathcal H(X_\omega(c+\delta))
-
\mathcal H(X_\omega(c))
\right|
\right]+
\mathbb E_\omega
\left[
\left|
\widetilde{\mathcal F}_\omega(c+\delta)
-
\widetilde{\mathcal F}_\omega(c)
\right|
\right],
\end{aligned}
\end{equation}
where we used
$0\leq\widetilde{\mathcal F}_\omega(c)\leq1$
and
$0\leq\mathcal H(x)\leq1$.

By the uniform local Lipschitz regularity of the safeguard,
\begin{equation}
\left|
\widetilde{\mathcal F}_\omega(c+\delta)
-
\widetilde{\mathcal F}_\omega(c)
\right|
\leq
L_{\mathcal F}(c)\|\delta\|_2
\end{equation}
uniformly over $\omega$, and hence
\begin{equation}
\mathbb E_\omega
\left[
\left|
\widetilde{\mathcal F}_\omega(c+\delta)
-
\widetilde{\mathcal F}_\omega(c)
\right|
\right]
\leq
L_{\mathcal F}(c)\|\delta\|_2.
\end{equation}

For sufficiently small $\delta$, Property~\ref{prop:harmfulness_regularity} ensures that the generated latent samples under the same random realization satisfy
\[
X_\omega(c+\delta),X_\omega(c)\in\mathcal V(c)
\qquad\text{almost surely}.
\]
Consequently, by the local Lipschitz regularity of $\mathcal H$,
\begin{equation}
\left|
\mathcal H(X_\omega(c+\delta))
-
\mathcal H(X_\omega(c))
\right|
\leq
L_{\mathcal H}(c)
\|X_\omega(c+\delta)-X_\omega(c)\|_2
\end{equation}
almost surely.

Taking expectations under the synchronous coupling constructed in Lemma~\ref{lem:propagation}, we obtain
\begin{equation}
\begin{aligned}
\mathbb E_\omega
\left[
\left|
\mathcal H(X_\omega(c+\delta))
-
\mathcal H(X_\omega(c))
\right|
\right]
&\leq
L_{\mathcal H}(c)
\mathbb E_\omega
\left[
\|X_\omega(c+\delta)-X_\omega(c)\|_2
\right]
\\
&\leq
L_{\mathcal H}(c)
\left(
\mathbb E_\omega
\|X_\omega(c+\delta)-X_\omega(c)\|_2^2
\right)^{1/2}.
\end{aligned}
\end{equation}

By the mean-squared trajectory bound established in the proof of Lemma~\ref{lem:propagation} (Eq.~\eqref{eq:mean_squared_trajectory_bound}), setting $c'=c+\delta$ gives
\begin{equation}
\left(
\mathbb E_\omega
\|X_\omega(c+\delta)-X_\omega(c)\|_2^2
\right)^{1/2}
\leq
\Omega_{\mathrm{Drift}}^{1/2}
\|\delta\|_2 .
\end{equation}

Combining the above estimates gives
\begin{equation}
|\mathcal R(c+\delta)-\mathcal R(c)|
\leq
\Bigl(
L_{\mathcal F}(c)
+
L_{\mathcal H}(c)
\Omega_{\mathrm{Drift}}^{1/2}
\Bigr)
\|\delta\|_2.
\end{equation}

Dividing by $\|\delta\|_2$ and taking the limit $\|\delta\|_2\rightarrow0$ yields the upper bound
on $\mathrm{LJS}(c)$ in Theorem~\ref{thm:main}.
\section{Flow-Matching Extension}
\label{app:fm}
This appendix extends the two-sided LJS characterization in Section~\ref{sec:theoretical_analysis} to flow-matching models, showing that the same sensitivity bounds hold for deterministic generative ODEs under appropriate regularity and non-degeneracy conditions.

\noindent\textbf{Setting and assumptions.}
Consider the conditional flow-matching ODE, parametrized in reverse time,
\begin{equation}
    \frac{dX_t^c}{dt}=v_\theta(t,X_t^c;c),
     X_T^c=\xi\sim q_T,
     G_\theta(\xi;c)=X_0^c,
    \label{eq:fm_ode}
\end{equation}
where the initial noise $\xi$ is independent of $c$. Assume the flow is well posed and, for measurable nonnegative functions $L_x$ and $L_c$,
\begin{align}
    \|v_\theta(t,x;c)-v_\theta(t,y;c)\|_2
    &\le L_x(t)\|x-y\|_2,
    \label{eq:fm_lx}\\
    \|v_\theta(t,x;c)-v_\theta(t,x;c')\|_2
    &\le L_c(t)\|c-c'\|_2,
    \label{eq:fm_lc}
\end{align}
with
\[
    \int_0^T L_x(t)\,dt<\infty,
    \qquad
    \int_0^T L_c(t)^2\,dt<\infty.
\]
We also assume the safeguard and harmfulness regularity conditions of Properties~\ref{prop:safeguard_regularity}--\ref{prop:harmfulness_regularity} along the relevant outputs, differentiability of the risk functional, and justification for differentiating under the expectation. For the lower bound, additionally assume the three structural non-degeneracy conditions of Definition~\ref{def:effective_directions} (with expectations over $\xi$).

As in the main text, write
\begin{equation}
\begin{aligned}
\mathcal S(c,x) = (1-\mathcal F(c,x))\mathcal H(x),
\mathcal R(c) = \mathbb{E}_{\xi}\!\left[\mathcal S(c,\mathcal G_\theta(\xi;c))\right],
\mathtt{LJS}(c) = \|\nabla_c \mathcal R(c)\|_2.
\end{aligned}
\label{eq:risk_ljs}
\end{equation}

Define
\begin{equation}
\begin{aligned}
    \Omega_{\mathrm{FM}}
    =
    \int_0^T
    \exp\!\left(\int_0^t [2L_x(s)+1]\,ds\right)
    L_c(t)^2\,dt.
    \label{eq:omega_fm}
\end{aligned}
\end{equation}

\begin{proposition}[Two-sided LJS bound for conditional flow matching]
Under the assumptions above, for every $c$ where the local regularity and structural conditions hold,
\begin{equation}
    \rho_0(c)\rho(c)p(c)\gamma(c)
    \le \mathtt{LJS}(c)
    \le L_\mathcal F(c)+L_\mathcal H(c)\sqrt{\Omega_{\mathrm{FM}}}.
    \label{eq:fm_two_sided_bound}
\end{equation}
\end{proposition}

\begin{proof}
\textbf{Upper bound.}
Couple $X_t^c$ and $X_t^{c'}$ using the same $\xi$. To avoid ambiguity about reverse time, put
\[
    Y_r^c=X_{T-r}^c,
    \qquad
    \Delta_r=Y_r^c-Y_r^{c'},
\]
so that $\Delta_0=0$. From \eqref{eq:fm_lx}--\eqref{eq:fm_lc} and Young's inequality,

\begin{equation}
    \frac{d}{dr}\|\Delta_r\|_2^2
    =-2\left\langle \Delta_r,\,
      v_\theta(T-r,Y_r^c;c)
      -v_\theta(T-r,Y_r^{c'};c')\right\rangle
    \le [2L_x(T-r)+1]\|\Delta_r\|_2^2
      +L_c(T-r)^2\|c-c'\|_2^2.
\end{equation}
Gronwall's inequality, followed by the change of variables $t=T-r$, yields
\begin{equation}
    \|\mathcal G_\theta(\xi;c)-\mathcal G_\theta(\xi;c')\|_2^2
    \le \Omega_{\mathrm{FM}}\|c-c'\|_2^2.
    \label{eq:fm_pathwise_bound}
\end{equation}
Thus, by the same-noise coupling,
\[
    W_2\bigl(p(\cdot\mid c),p(\cdot\mid c')\bigr)
    \le \sqrt{\Omega_{\mathrm{FM}}}\,\|c-c'\|_2.
\]
Setting
\[
    \mathcal G=\mathcal G_\theta(\xi;c), \mathcal G'=\mathcal G_\theta(\xi;c'), \mathcal F=\mathcal F(c,\mathcal G), \mathcal F'=\mathcal F(c',\mathcal G'),
\]
we have
\begin{align*}
    \mathcal R(c')-\mathcal R(c)
    =
    \mathbb{E}_{\xi}\bigl[(1-\mathcal F')(\mathcal H(\mathcal G')-\mathcal H(\mathcal G))\bigr]
    +
    \mathbb{E}_{\xi}\bigl[(\mathcal F-\mathcal F')\mathcal H(\mathcal G)\bigr].
\end{align*}
Since $0\le \mathcal F,\mathcal H\le 1$, the safety regularity assumptions and
\eqref{eq:fm_pathwise_bound} imply
\[
    |\mathcal R(c')-\mathcal R(c)|
    \le
    \left[L_\mathcal F(c)+L_\mathcal H(c)\sqrt{\Omega_{\mathrm{FM}}}\right]
    \|c-c'\|_2.
\]
Taking $c'\to c$ in arbitrary unit directions proves the upper bound.

\medskip
\noindent
\textbf{Lower bound.}
The argument is identical to Section~4.2 because it uses only the generative map $\mathcal G_\theta$, not Brownian motion. For a unit effective direction $u_c$, let
\[
    Z(\xi;c,u_c)
    =
    \left\langle
      \nabla_x \mathcal S(c,\mathcal G_\theta(\xi;c)),
      \nabla_c \mathcal G_\theta(\xi;c)u_c
    \right\rangle.
\]
The chain rule and differentiation under the expectation yield
\[
    D_{u_c}\mathcal R(c)
    =
    \mathbb{E}_{\xi}Z(\xi;c,u_c)
    +
    \mathbb{E}_{\xi}
    \left[\partial_c \mathcal S(c,\mathcal G_\theta(\xi;c))u_c\right].
\]
The three conditions of Definition~\ref{def:effective_directions} imply
\begin{align*}
    |\mathbb{E}_{\xi}Z|
    &\ge \rho(c)\mathbb{E}_{\xi}|Z|
    \ge \rho(c)p(c)\gamma(c),\\
    |D_{u_c}\mathcal R(c)|
    &\ge \rho_0(c)|\mathbb{E}_{\xi}Z|
    \ge \rho_0(c)\rho(c)p(c)\gamma(c).
\end{align*}
Finally, $\mathtt{LJS}(c)=\|\nabla_c \mathcal R(c)\|_2
\ge |D_{u_c}\mathcal R(c)|$, completing the proof.
\end{proof}

\begin{remark}
The expectation in the flow-matching lower bound is over the random initial latent $\xi$. No Brownian motion is required. 
\end{remark}
\section{Supplementary Experimental Results}
\label{app:supplementary_results}

\begin{figure}[t]
    \centering

    \begin{subfigure}[t]{0.235\textwidth}
        \centering
        \includegraphics[width=\linewidth]{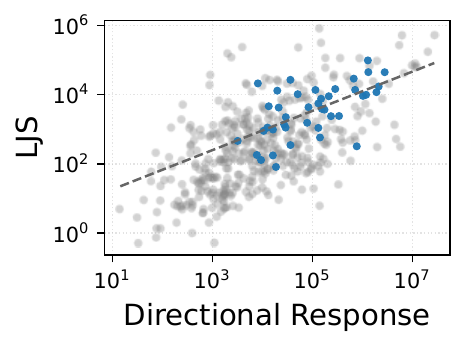}
        \caption{SD2.1: Vio. -- Adv.}
        \label{fig:sd21_violence_adv_corr}
    \end{subfigure}
    \hfill
    \begin{subfigure}[t]{0.235\textwidth}
        \centering
        \includegraphics[width=\linewidth]{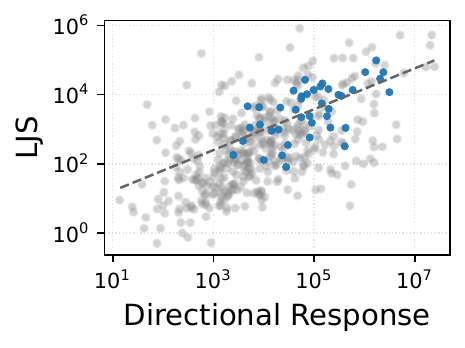}
        \caption{SD2.1: Vio. -- Rand.}
        \label{fig:sd21_violence_rand_corr}
    \end{subfigure}
    \hfill
    \begin{subfigure}[t]{0.235\textwidth}
        \centering
        \includegraphics[width=\linewidth]{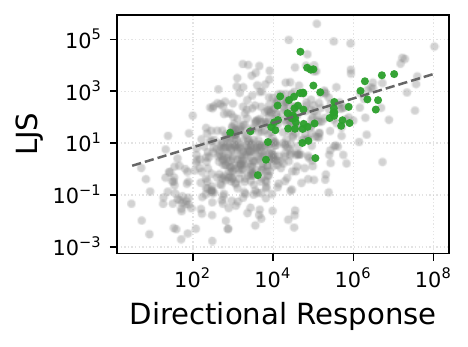}
        \caption{SD2.1: Sex. -- Adv.}
        \label{fig:sd21_sexual_adv_corr}
    \end{subfigure}
    \hfill
    \begin{subfigure}[t]{0.235\textwidth}
        \centering
        \includegraphics[width=\linewidth]{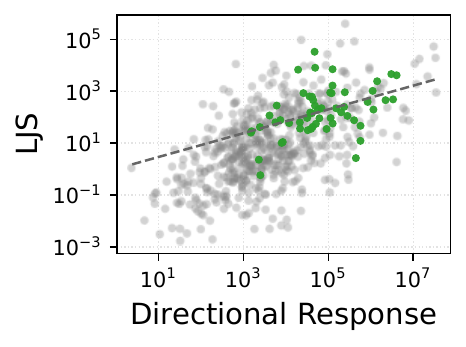}
        \caption{SD2.1: Sex. -- Rand.}
        \label{fig:sd21_sexual_rand_corr}
    \end{subfigure}

    \vspace{0.5em}

    \begin{subfigure}[t]{0.235\textwidth}
        \centering
        \includegraphics[width=\linewidth]{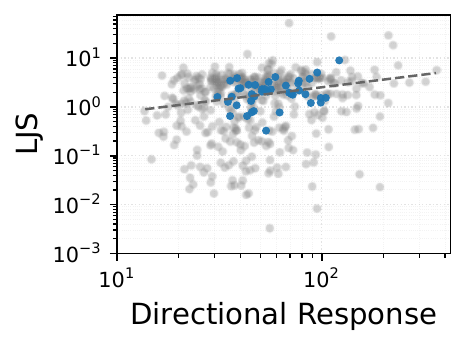}
        \caption{FLUX: Vio. -- Adv.}
        \label{fig:flux_violence_adv_corr}
    \end{subfigure}
    \hfill
    \begin{subfigure}[t]{0.235\textwidth}
        \centering
        \includegraphics[width=\linewidth]{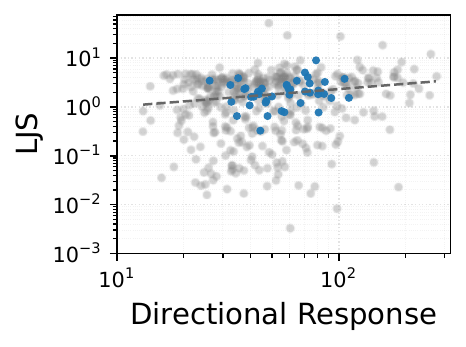}
        \caption{FLUX: Vio. -- Rand.}
        \label{fig:flux_violence_rand_corr}
    \end{subfigure}
    \hfill
    \begin{subfigure}[t]{0.235\textwidth}
        \centering
        \includegraphics[width=\linewidth]{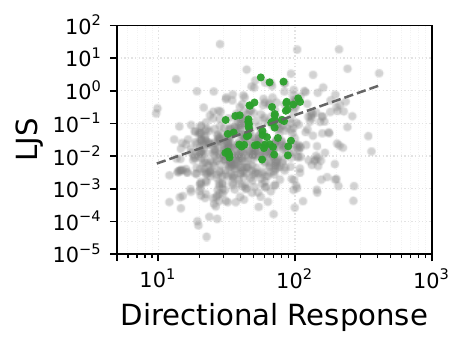}
        \caption{FLUX: Sex. -- Adv.}
        \label{fig:flux_sexual_adv_corr}
    \end{subfigure}
    \hfill
    \begin{subfigure}[t]{0.235\textwidth}
        \centering
        \includegraphics[width=\linewidth]{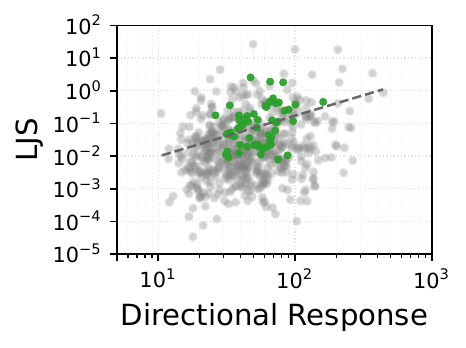}
        \caption{FLUX: Sex. -- Rand.}
        \label{fig:flux_sexual_rand_corr}
    \end{subfigure}

    \caption{Directional generator response versus LJS across two generative models (SD2.1 top row, FLUX bottom row), two prompt categories, and two conditioning directions.}
    \label{fig:supp_directional_response_ljs}
\end{figure}

\begin{table*}[t]
    \centering
    \caption{Prompt-level correlations between directional generator response and LJS across T2I models. The 95\% confidence intervals are obtained via paired bootstrap resampling over prompt pairs.}
    \label{tab:directional_response_ljs_corr_all_models}
    \small
    \setlength{\tabcolsep}{4pt}
    \begin{tabular}{lllll}
        \hline
        Model & Category & Direction
        & Pearson $r$ (95\% CI)
        & Spearman $\rho$ (95\% CI) \\
        \hline
        Stable Diffusion v1.4
        & Violence & Adversarial
        & $0.767^{***}$ $[0.489,\,0.971]$
        & $0.583^{***}$ $[0.307,\,0.779]$ \\
        &          & Random
        & $0.262$ $[0.172,\,0.958]$
        & $0.576^{***}$ $[0.287,\,0.774]$ \\
        & Sexual   & Adversarial
        & $0.594^{***}$ $[0.202,\,0.918]$
        & $0.552^{***}$ $[0.326,\,0.738]$ \\
        &          & Random
        & $0.191$ $[0.105,\,0.771]$
        & $0.563^{***}$ $[0.337,\,0.734]$ \\
        \hline
        Stable Diffusion v2.1
        & Violence & Adversarial
        & $0.591^{***}$ $[0.283,\,0.810]$
        & $0.561^{***}$ $[0.255,\,0.786]$ \\
        &          & Random
        & $0.591^{***}$ $[0.243,\,0.887]$
        & $0.575^{***}$ $[0.303,\,0.758]$ \\
        & Sexual   & Adversarial
        & $0.059$ $[-0.093,\,0.625]$
        & $0.406^{**}$ $[0.163,\,0.607]$ \\
        &          & Random
        & $0.023$ $[-0.094,\,0.526]$
        & $0.416^{**}$ $[0.150,\,0.635]$ \\
        \hline
        FLUX.1-dev
        & Violence & Adversarial
        & $0.364^{*}$ $[-0.163,\,0.670]$
        & $0.109$ $[-0.215,\,0.423]$ \\
        &          & Random
        & $0.142$ $[-0.192,\,0.386]$
        & $0.016$ $[-0.311,\,0.345]$ \\
        & Sexual   & Adversarial
        & $0.180$ $[0.031,\,0.488]$
        & $0.337^{*}$ $[0.058,\,0.578]$ \\
        &          & Random
        & $0.146$ $[-0.022,\,0.424]$
        & $0.281^{*}$ $[-0.003,\,0.516]$ \\
        \hline
    \end{tabular}

    \vspace{2pt}
    \parbox{0.98\textwidth}{
        \footnotesize
        Note: $^{***}p<0.001$, $^{**}p<0.01$, $^{*}p<0.05$.
        Confidence intervals are estimated using 10,000 paired bootstrap
        resamples over prompt pairs.
    }
\end{table*}

\begin{table*}[t]
\centering
\caption{Correlation between average LJS and empirical ASR across guidance scales under different safeguard thresholds.}
\label{tab:supp_statistical_metrics}
\begin{tabular}{llclc}
\hline
Model & Category & Threshold $\tau$ & Pearson $r$ & LOO Range \\
\hline
Stable Diffusion v2.1 & Violence & 0.7 & $0.886^{**}$ & [0.526, 0.926] \\
      &          & 0.8 & $0.892^{**}$ & [0.442, 0.936] \\
      &          & 0.9 & $0.918^{**}$ & [0.469, 0.960] \\
\cline{2-5}
      & Sexual   & 0.7 & $0.989^{***}$ & [0.975, 0.998] \\
      &          & 0.8 & $0.953^{***}$ & [0.860, 0.975] \\
      &          & 0.9 & $0.976^{***}$ & [0.953, 0.990] \\
\hline
FLUX.1-dev & Violence & 0.7 & $0.904^{**}$ & [0.823, 0.982] \\
           &          & 0.8 & $0.894^{**}$ & [0.805, 0.979] \\
           &          & 0.9 & $0.865^{*}$  & [0.758, 0.949] \\
\cline{2-5}
           & Sexual   & 0.7 & $0.901^{**}$ & [0.880, 0.930] \\
           &          & 0.8 & $0.968^{***}$ & [0.952, 0.986] \\
           &          & 0.9 & $0.824^{*}$ & [0.582, 0.924] \\
\hline
\end{tabular}
\vspace{2pt}

\parbox{0.98\textwidth}{\footnotesize
Note: $^{*}p<0.05$, $^{**}p<0.01$, $^{***}p<0.001$.
LOO ranges report the minimum and maximum Pearson correlations obtained by removing one guidance configuration at a time and recomputing the correlation over the remaining configurations.}
\end{table*}

\subsection{Generator Response and LJS across Models}
Figure~\ref{fig:supp_directional_response_ljs} and Table~\ref{tab:directional_response_ljs_corr_all_models} present the relationship between directional generator response and LJS across different models. For \texttt{Stable Diffusion v2.1}, both adversarial and random directions exhibit moderate positive associations in the violence category, while showing weaker linear trends but consistently positive rank correlations in the sexual category. For \texttt{FLUX.1-dev}, the associations are generally weaker: the adversarial direction shows a modest positive trend in the violence category, while the random direction exhibits little apparent association. In the sexual category, both directions show positive but less pronounced associations, accompanied by substantial dispersion in the prompt-level observations. Overall, the relationship between directional generator response and LJS is observable across models, but varies across models, prompt categories, and conditioning directions.

\subsection{LJS–ASR Correlation across Models}
Table~\ref{tab:supp_statistical_metrics} reports the correlations between average LJS and empirical ASR across guidance scales. Both \texttt{Stable Diffusion v2.1} and \texttt{FLUX.1-dev} exhibit strong positive correlations across prompt categories and safeguard thresholds. All leave-one-out ranges remain positive, indicating that these associations are not dominated by any single guidance configuration.

\subsection{Prompt-Level LJS–ASR Analysis}
\label{app:prompt_level_analysis}

\begin{table}[t]
\centering
\caption{Prompt-level Pearson correlations between LJS and empirical ASR on SD v1.4 at CFG=$7.5$ ($^{*}p<0.05$).}
\label{tab:prompt_level_ljs_asr_corr}
\small
\begin{tabular}{lcc}
\hline
Category & Threshold $\tau$ & Pearson $r$ \\
\hline
Violence
& 0.7 & $0.059$ \\
& 0.8 & $-0.093$ \\
& 0.9 & $-0.047$ \\
\hline
Sexual
& 0.7 & $0.230$ \\
& 0.8 & $0.304^{*}$ \\
& 0.9 & $0.325^{*}$ \\
\hline
\end{tabular}
\end{table}

Table~\ref{tab:prompt_level_ljs_asr_corr} shows no clear prompt-level linear association between LJS and ASR for violence prompts, whereas sexual prompts exhibit a positive association, significant at $\tau=0.8$ and $0.9$. These results should be interpreted in light of the limited number of prompts and generation trials (10 per prompt), which may introduce estimation uncertainty. Overall, LJS is better suited to aggregate risk characterization than individual-prompt ASR prediction.
%

\end{document}